\documentclass[twocolumn,3p,authoryear]{elsarticle}

\usepackage[utf8]{inputenc}
\usepackage[T1]{fontenc}
\usepackage{stix}          
\usepackage{amsmath}       

\usepackage{graphicx}
\usepackage{float}                 
\usepackage{placeins}              
\usepackage{rotating}              
\usepackage{dblfloatfix}           
\usepackage{caption}
\usepackage{booktabs}
\usepackage{array}
\usepackage{tabularx}
\usepackage{multirow}
\usepackage{makecell}
\usepackage[table]{xcolor}

\newcolumntype{L}[1]{>{\raggedright\arraybackslash}p{#1}}
\newcolumntype{Y}{>{\raggedright\arraybackslash}X}
\newcommand{\tabitem}{\hangindent=0.8em\hangafter=1\makebox[0.8em][l]{\raisebox{0.25ex}{\tiny\textbullet}}}
\newcommand{\lightrule}{\arrayrulecolor{black!20}\midrule[0.4pt]\arrayrulecolor{black}}
\newcommand{\thinrule}{\arrayrulecolor{black!20}\specialrule{0.3pt}{1pt}{1pt}\arrayrulecolor{black}}
\newcommand{\up}{$\uparrow$}
\newcommand{\down}{$\downarrow$}

\usepackage{lineno}        
\usepackage{xurl}          
\newcommand{\msq}{m\textsuperscript{2}}
\newcommand{\kmsq}{km\textsuperscript{2}}

\newcommand{\dHref}{\Delta H_{\mathrm{ref}}}
\newcommand{\dHraw}{\Delta H_{\mathrm{raw}}}
\newcommand{\dHpred}{\Delta H_{\mathrm{pred}}}
\newcommand{\dHtref}{\Delta\widetilde{H}_{\mathrm{ref}}}
\newcommand{\dHtpred}{\Delta\widetilde{H}_{\mathrm{pred}}}

\usepackage[breaklinks=true]{hyperref}
\hypersetup{colorlinks=true}
\definecolor{linkblue}{rgb}{0.10, 0.25, 0.75}   
\AtBeginDocument{\hypersetup{citecolor=linkblue, linkcolor=linkblue, urlcolor=linkblue}}
\usepackage[capitalize]{cleveref}

\begin{document}

\begin{frontmatter}

\title{SERA-D: Mapping Canopy Height Change Directly from Sentinel Time Series}

\author[LSCE]{Thomas Boudras}
\author[LSCE,Kayrros]{Ibrahim Fayad}
\author[INRAE]{Jean-Pierre Wigneron}
\author[KU]{Rasmus Fensholt}
\author[KU]{Martin Brandt}
\author[KU]{Ke Huang}
\author[LSCE]{Philippe Ciais}

\affiliation[LSCE]{
    organization={Laboratoire des Sciences du Climat et de l'Environnement (LSCE), CEA, CNRS, UVSQ, Université Paris-Saclay},
    city={Gif-sur-Yvette},
    country={France}
}

\affiliation[Kayrros]{
    organization={Kayrros SAS},
    city={Paris},
    postcode={75009},
    country={France}
}

\affiliation[KU]{
    organization={Department of Geography and Geology, University of Copenhagen},
    addressline={Øster Voldgade 10},
    city={Copenhagen},
    postcode={DK-1350},
    country={Denmark}
}

\affiliation[INRAE]{
    organization={INRAE, Bordeaux Aquitaine Center},
    addressline={71 avenue E. Bourlaux, CS 20032},
    postcode={33882},
    city={Villenave d'Ornon},
    country={France}
}

\begin{abstract}

Monitoring forest growth and disturbances is essential for carbon accounting and forest management. Most products derived from satellite imagery map tree cover loss as a binary label at 10 to 30~m resolution. They largely miss small disturbances and do not capture vertical growth. Other products compare canopy height maps predicted at different dates to monitor forest change, but the quality of this approach is often affected by noise in the individual predictions. We present SERA-D, a deep learning super-resolution model that directly predicts canopy height difference maps at 1~m resolution from Sentinel-1 and Sentinel-2 time series. It is trained on denoised differences between successive airborne laser scanning (ALS) acquisitions in France, with an encoder based on SERA-H, which is a model pretrained for canopy height mapping. We evaluate SERA-D on four test zones in France and one in Denmark, against six existing growth and disturbance products. Our predicted growth is correlated with the ALS reference ($r = 0.64$ when aggregated to 100~m resolution, in the Bauges test zone, against at most 0.17 for the two available growth products), but its amplitude is underestimated. For disturbance detection, SERA-D offers the best balance between precision and recall among the products based on freely available satellite images. For medium-sized disturbances, between 100 and 400~\msq{}, SERA-D detects 52\% of the disturbance events in the Bauges zone, against 17\% for the best other Sentinel- or Landsat-based product. For disturbances larger than 400~\msq{}, SERA-D approaches the performance of FORMSpoT, which is based on 1.5~m SPOT-6/7 images. Our model detects 92\% of the events with a precision of 86\%, against 95\% and 91\% for FORMSpoT. In Denmark, SERA-D retains this advantage over the available products without the need for retraining. Learning height changes directly from Sentinel-1 and Sentinel-2 time series therefore appears as a promising way to monitor forest dynamics at fine scale with freely available data.

\end{abstract}


\end{frontmatter}

\section{Introduction}
\label{sec:introduction}

Forests are one of the main natural carbon sinks, absorbing about 3.5~PgC each year, which is equivalent to almost half of fossil fuel emissions \citep{pan_enduring_2024}. Their carbon accumulation rate is not constant, a growing forest sequesters carbon, whereas a discrete disturbance event (logging, windthrow, fire, dieback) releases a fraction of the previously stored carbon. Under the combined pressure of climate change and human exploitation, the frequency and intensity of disturbances are increasing in Europe and worldwide \citep{seidl_forest_2017, senf_mapping_2021}. Accurately monitoring the evolution of forest dynamics from growth and disturbances is therefore a central concern for carbon accounting, sustainable management, and mitigation policies.

At the local scale, national forest inventories (NFIs) constitute the reference ground truth. Relying on \textit{in situ} measurements of tree height, species and diameter at breast height, they provide reliable local samples of forest resources. However, the revisit of NFIs is generally infrequent and their sampling is sparse. In the French case, the NFI revisits about 5,000 semi-permanent plots per year, measured five years earlier \citep{schwartz_formspot_2025}. Each plot covers at most about 700~\msq{} (15~m radius). Only about 3.5~\kmsq{} are thus measured each year, out of about 173,000~\kmsq{} of French forest \citep{ign_memento_2023}. Such sampling provides robust national statistics, but cannot map rapid and fine-scale forest changes. Remote sensing has emerged as a complementary approach. The systematic and repeated coverage of satellite imagery extends forest information well beyond the footprint of inventory sample plots.

In the optical domain, long Landsat time series allow tree cover loss to be mapped by detecting associated spectral breaks. \citet{hansen_high-resolution_2013} relied on an ensemble of decision trees applied to spectral metrics to identify these breaks, producing the Global Forest Change (GFC) map of annual tree cover loss. \citet{viana-soto_european_2025} also relied on decision-tree ensembles to create the European Forest Disturbance Atlas (EFDA), an annual map of disturbances from Landsat since 1985. Each disturbance patch is also attributed to a causal agent: wind/bark beetle, fire, or harvest. The deadtrees.earth product \citep{mosig_sub-pixel_2026, mosig_deadtreesearth_2026} moved beyond a binary representation of disturbance by estimating, for each pixel at 10~m resolution, the fraction of tree cover and the fraction of standing deadwood. To this end, the authors used a transformer-based deep learning model applied to Sentinel-2 time series and trained on labels derived from centimeter-scale drone orthophotos. The authors showed that disturbances can be detected from the evolution of these fractions over time, either as a loss of tree cover or as an increase in standing deadwood.

In the radar domain, Sentinel-1 time series, insensitive to cloud cover, have facilitated loss monitoring, particularly in cloud-prone tropical regions. \citet{bouvet_use_2018} exploited the radar shadows at the edges of deforested patches to detect and reconstruct deforested areas. \citet{ygorra_monitoring_2021} applied a cumulative sum (CuSum) algorithm that aggregates the temporal deviations of the signal to improve the localization of the breaks associated with tree cover loss. \citet{reiche_forest_2021} converted radar backscatter into forest/non-forest probabilities and then confirmed each loss alert through a Bayesian update over successive observations, providing near-real-time disturbance alerts.

Deployable at large scale, these various methods nonetheless remain centered on the notion of tree cover loss, and most of them are limited to a binary loss/no-loss label, without a continuous measure of its magnitude. Moreover, some of them detect the horizontal growth of tree cover \citep{hansen_high-resolution_2013}, but not its vertical growth. In other words, they capture a gain in area resulting from the lateral expansion of crowns or the advance of the forest at its margins, but not the increase in height of established stands. Their spatial resolution, between 10 and 30~m, misses small-scale disturbances, which can represent a substantial share of the disturbed area. For instance, in the Amazon, natural disturbances smaller than 1000~\msq{} were found to account for 98\% of carbon losses \citep{espirito-santo_size_2014}.

Canopy height maps offer a way to overcome these limitations. By providing information on canopy height, they give access to a continuous measure of both height losses and vertical growth. Deep learning models can be trained to produce height maps from satellite imagery such as Sentinel, SPOT, Maxar or PlanetScope, using reference heights from spaceborne LiDAR (GEDI) or airborne laser scanning (ALS) \citep{liu_overlooked_2023, schwartz_forms_2023,pauls_estimating_2024, tolan_very_2024}. Several studies have then examined forest evolution by comparing two height maps produced at different dates \citep{kalinicheva_super-resolved_2026, pauls_capturing_2026, boudras_sera-h_2026, fogel_open-canopy_2025}. However, changes in height between two prediction periods are very often dominated by noise, coming from model uncertainty and acquisition variations between satellite images. This makes disturbance detection prone to false positives and masks the subtle signal of vertical growth. Several strategies have been proposed to mitigate this noise effect. At the European scale, \citet{turubanova_tree_2023} produced an annual 30~m height time series from Landsat, calibrated on ALS and GEDI data. As a post-processing step, a separate canopy removal model and rules on loss and growth were used to make the time series temporally consistent. In France, \citet[FORMS-T]{schwartz_retrieving_2025} produced a time series of canopy height maps from Sentinel-1 and Sentinel-2 imagery. Each annual map was predicted independently of the others. They also post-processed the time series to better align it with a biophysically plausible evolution. In a second model, this time relying on higher-resolution SPOT imagery, \citet[FORMSpoT]{schwartz_formspot_2025} turned to total variation denoising (TV-denoising) for this post-processing step. This filtering removes a large part of the false disturbance detections, but dampens the signal of vertical growth. \citet{pauls_echosat_2026} incorporated a biophysical constraint on change directly into the learning process of the model. Their multi-date model was trained to produce a time series of height maps with a biophysically plausible evolution. These studies have achieved advances in monitoring forest dynamics but nonetheless systematically rely on the intermediate step of producing individual height maps, which may introduce artifacts and fail to focus the learning on the change information that is the ultimate objective.

Our approach builds on this height-based line of work. Rather than estimating two independent height maps and then calculating a change, we train a model to directly predict the canopy height change from Sentinel-1 and Sentinel-2 time series. By supervising the learning on the change signal alone, this strategy avoids the noise inherent in subtracting independent predictions, while preserving the richness of a continuous and signed prediction, characterizing approaches based on height comparison. Leveraging transfer learning from a pretrained canopy height model \citep{boudras_sera-h_2026}, our model, called SERA-D (Super-resolution for Environmental Rapid Analysis - Difference), estimates the canopy height difference between two Sentinel acquisition periods at a 1~m resolution from native Sentinel imagery at 10~m resolution. For the training, the model is optimized through direct comparison with the difference between two previously denoised successive ALS acquisitions. In this study, we assess to what extent SERA-D can retrieve the canopy height change signal, both growth and disturbances, and how it compares with existing products.

\section{Data}
\label{sec:data}

The training of SERA-D combines multi-modal Sentinel-1 and Sentinel-2 time series, used as model inputs, with airborne laser scanning (ALS) revisits, used as reference. The datasets used in this study are summarized in \cref{tab:data}. This section describes the location and characteristics of the revisit zones in France and Denmark, introduces the reference canopy height difference ($\dHref$) derived from these acquisitions, and details the characteristics and structure of the Sentinel-1 and Sentinel-2 data used as model inputs. It finally describes how these data are organized into a training dataset.

\begin{table*}[t]
\centering
\footnotesize
\renewcommand{\arraystretch}{1.15}
\begin{tabularx}{\textwidth}{L{2.5cm} L{2.0cm} >{\hsize=0.85\hsize}Y >{\hsize=1.15\hsize}Y}
\toprule
\textbf{Dataset} & \textbf{Use in the study} & \textbf{Coverage and period} & \textbf{Pre-processing and details} \\

\midrule
\multicolumn{4}{l}{\textsc{Reference data}} \\
\cmidrule{1-4}

ALS revisits, France (LiDAR HD, IGN and ONF campaigns) & Reference for training and validation &
\tabitem 5 zones (Andaine, Jura-Doubs, Joux-Fresse, Ragonne, Vosges)\par
\tabitem One acquisition pair per zone, acquired between 2016 and 2024\par
\tabitem 2,521~\kmsq{} (training)\par
\tabitem 258~\kmsq{} (validation) &
\tabitem Same-season ALS pair selection\par
\tabitem Pre-computed CHMs (LiDAR HD at 0.5~m, other campaigns at 1~m)\par
\tabitem Pair of CHMs at 1~m, harmonized (max-pooling, co-registration)\par
\tabitem Non-forest set to 0 (below 5~m at both dates)\par
\tabitem Spurious disturbances masked\par
\tabitem Spurious growth masked\par
\tabitem Median filter on undisturbed pixels \\

\lightrule

ALS revisits, France (LiDAR HD, IGN and ONF campaigns) & Reference for test &
\tabitem 4 zones (Barousse, Bauges, Chartreuse, Spincourt)\par
\tabitem One acquisition pair per zone, acquired between 2016 and 2025\par
\tabitem 660~\kmsq &
\tabitem Same-season ALS pair selection\par
\tabitem Pre-computed CHMs (LiDAR HD at 0.5~m, other campaigns at 1~m)\par
\tabitem Pair of CHMs at 1~m, harmonized (max-pooling, co-registration)\par
\tabitem Non-forest set to 0 (below 5~m at both dates)\par
\tabitem Spurious disturbances masked\par
\tabitem Spurious growth masked\par
\tabitem Median filter on undisturbed pixels \\

\lightrule

ALS revisits, Denmark (DHM) & Reference for Test (disturbances only) &
\tabitem 1 zone (Lolland-Falster)\par
\tabitem Acquisition in 2018 and 2023\par
\tabitem 313~\kmsq &
\tabitem CHM at 0.5~m from point clouds, max-pooled to 1~m\par
\tabitem Non-forest set to 0 (below 5~m at both dates)\par
\tabitem Spurious disturbances masked\par
\tabitem Spurious growth masked\par
\tabitem Median filter on undisturbed pixels \\

\midrule
\multicolumn{4}{l}{\textsc{Input data}} \\
\cmidrule{1-4}

Sentinel-2 L2A & Model input &
\tabitem All zones of ALS\par
\tabitem 120-day window per ALS date &
\tabitem 10 bands: B2--B8A, B11, B12 (\cref{sec:input_data})\par
\tabitem Cloud filtering (scene and pixel)\par
\tabitem Band clipping\par
\tabitem Resampling to 10~m \\

\lightrule

Sentinel-1 GRD & Model input &
\tabitem All zones of ALS\par
\tabitem 120-day window per ALS date &
\tabitem VV and VH, ascending and descending orbits (\cref{sec:input_data})\par
\tabitem Conversion to dB and clipping to $[-30, 0]$~dB\par
\tabitem Resampling to 10~m \\

\bottomrule
\end{tabularx}

\caption{\textbf{Data used in this study.} Reference data are derived from ALS revisits in France and Denmark, and input data from Sentinel-1 and Sentinel-2 time series. The dates and time interval of each zone are given in \cref{tab:als_sites}, and the pre-processing of the reference is detailed in Supplementary~\ref{sec:supp_als} and~\ref{sec:supp_reference}.}

\label{tab:data}
\end{table*}

\subsection{Reference data}
\label{sec:reference_data}

\begin{figure*}[t]
\centering
\includegraphics[width=\textwidth]{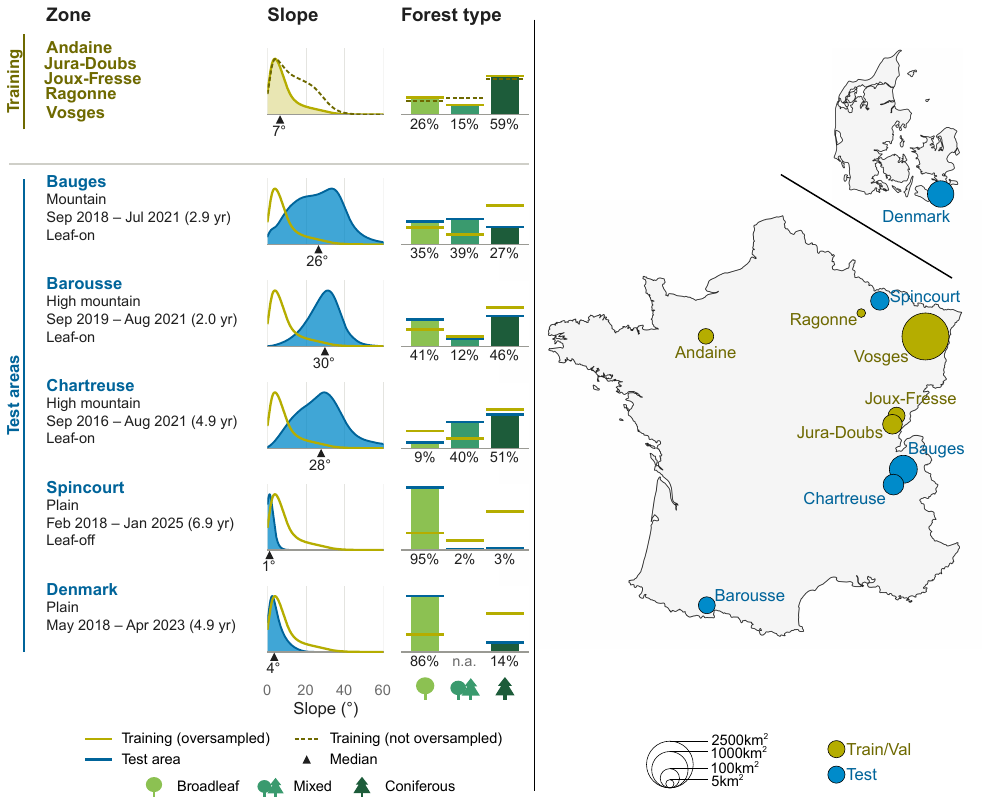}
\caption{\textbf{ALS revisit zones and characteristics of the training and test zones.} Left: terrain type, ALS acquisition dates and interval, phenological period, slope distribution and share of broadleaf, mixed and coniferous forests, for the training and validation zones (grouped) and each test zone. Forest types come from the BD Forêt v2 in France and from the Copernicus Dominant Leaf Type layer in Denmark, which has no mixed class (n.a.). Training distributions are shown with (solid line) and without (dashed line) oversampling, and the oversampled one is repeated on each test zone for comparison. Right: location of the training and validation zones (yellow) and of the test zones (blue). The size of each circle is proportional to the surface covered by the ALS revisits.}
\label{fig:study_area}
\end{figure*}

The reference data are pairs of canopy height models (CHM) derived from ALS revisits of the same zone. In France, we identified nine zones with ALS revisits, covering a total area of 3,439~\kmsq{} (\cref{fig:study_area}). For each zone, the first acquisition comes from campaigns provided by the National Forest Office (ONF), the French National Institute of Geographic and Forest Information (IGN) or a local institution such as the Bauges Regional Natural Park. The revisit comes from the national LiDAR HD program of IGN\footnote{\url{https://geoservices.ign.fr/lidarhd}}. All acquisitions fall within the period from 2016 to 2025, and the time interval between the two revisits ranges from 2 to 7 years depending on the zone (\cref{tab:als_sites}). Growth represents a weak signal, and changes in foliage between acquisitions can create significant noise. To limit this effect, the nine French zones were selected because their paired acquisitions were made during the same phenological period: both acquisitions are either leaf-on, from May to September, or leaf-off, from November to March.

We also used one zone in Denmark, on the islands of Lolland and Falster, covering 313~\kmsq{}. Its two acquisitions come from the Digital Elevation Model of Denmark (DHM) and were made in May 2018 and April 2023. As this pair does not meet the phenological criterion, this zone was used only to evaluate disturbance detection.

The two CHMs of each zone were subtracted to obtain a height change map at 1~m resolution, $\dHraw = H_{\mathrm{ref},t_2} - H_{\mathrm{ref},t_1}$. This map remains subject to noise, including differences in acquisition conditions, variations in point cloud density, and inherent scanning noise. We therefore applied a multi-step denoising protocol. First, to focus on forests, non-forest pixels (below 5~m at both dates) were set to zero. Second, small spurious disturbances were masked (loss patches below 10~\msq{}), as they are more likely due to noise between the two acquisitions than to real tree losses. Third, spurious growth was masked (above 1.10~m or 15\% per year). It mostly corresponds to the horizontal growth of crowns, which appears in the top-down view as a strong vertical growth, although no vertical growth has occurred. Masked spurious growth and disturbance pixels were set to NaN rather than 0, so that these unreliable pixels were ignored by the training loss (\cref{sec:training}). Finally, a 5$\times$5 median filter was applied to undisturbed pixels to smooth the growth signal. The resulting denoised map, $\dHref$, was used as reference for training and evaluation.

We kept the reference at 1~m resolution. Such a fine resolution is of limited importance for characterizing growth, but it is critical for capturing small-scale disturbances. Rather than degrading the reference, we therefore upsampled the model output to 1~m, as described in \cref{sec:architecture}, so that no information in the reference was lost.

Further details on the ALS revisit zones, the CHM processing and the denoising protocol are given in Supplementary~\ref{sec:supp_als} and~\ref{sec:supp_reference}.

\subsection{Input data}
\label{sec:input_data}

To predict canopy height change maps, our model utilizes input image data from the Sentinel-1 and Sentinel-2 missions of the European Space Agency's (ESA) Copernicus program. This combines information on spectral properties of optical imagery and structural information provided by radar. The images were retrieved using the geefetch package \citep{belouze_geefetch_2025}, which interfaces with the Google Earth Engine (GEE) API.

We used 10 Sentinel-2 (S2) bands from the Level-2A (L2A) product. These bands include visible and near-infrared channels (B2, B3, B4, B8), as well as Red-Edge bands (B5, B6, B7, B8A) and short-wave infrared bands (B11, B12), all resampled to 10~m. This optical information captures vegetation reflectance and structure. The reflectances are stored as surface reflectance scaled by 10,000. They were clipped band-wise (B2--B5: $[0, 1800]$; B6, B7, B11, B12: $[0, 3600]$; B8, B8A: $[0, 5400]$). 

We used Sentinel-1 (S1) radar data derived from the Ground Range Detected (GRD) product with VV and VH polarizations, which are sensitive to canopy structure and biomass. Both ascending (S1\textsubscript{asc}, south-to-north) and descending (S1\textsubscript{dsc}, north-to-south) orbits were acquired to provide two opposing look directions, which mitigates radar distortions such as shadowing or layover and ensures a more comprehensive capture of the canopy geometry. The backscatter was converted to dB and clipped to $[-30, 0]$~dB. No speckle filtering was applied, as the model is expected to filter this noise by exploiting the temporal redundancy of the time series. All images were resampled to 10~m.

\subsection{Training dataset preparation}
\label{sec:dataset_preparation}

Building the training dataset for SERA-D requires converting the $\dHref$ reference and Sentinel imagery described above into a structured set of tiles, each pairing two Sentinel-1/Sentinel-2 time series (one per acquisition date) with its corresponding $\dHref$ reference target. This involves dividing the study zones into training, validation, and test tiles, organizing the satellite time series associated with each tile, and addressing the resulting spatial imbalance through oversampling and data augmentation.

\subsubsection{Tile division and data split}
\label{sec:tile_division}

We divided each of the nine French ALS revisit zones into 1~\kmsq{} tiles, yielding a total of 3,439 tiles. We distinguished three types of tiles: training tiles for model training, validation tiles for hyperparameter optimization, and test tiles held out for the final evaluation of metrics. To avoid the risk of data leakage, we reserved four of the nine zones exclusively for testing, totaling 660 tiles (19.2\% of the total). The remaining zones were randomly split into training and validation tiles, which yielded a total of 2,521 training tiles and 258 validation tiles (73.3\% and 7.5\% of the total, respectively). The Danish zone, divided in the same way into 313 tiles, was used as an independent test set.

\subsubsection{Sentinel time series organization}
\label{sec:time_series}

For each tile of the dataset, satellite image acquisition dates were selected based on the time of the associated reference ALS campaign, to be phenologically consistent. If the ALS acquisition took place during the leaf-off period, Sentinel data were collected within a 120-day window centered on the nearest February 1. Conversely, for a leaf-on acquisition, the time window was centered on July 1. Harmonized Sentinel-2 L2A data are only available from March 2017. For the ALS acquisitions of Chartreuse and Jura-Doubs, made in 2016, we therefore used the same window of the following year. Within this window, Sentinel-2 images with more than 40\% total cloud cover or 20\% high-probability clouds were excluded to ensure the quality of the optical data. At the pixel level, any area with a cloud probability exceeding 40\% or flagged by the Sentinel-2 QA60 band was systematically masked.

From the set of Sentinel images captured over this window, we formed, for each ALS acquisition, all possible triplets (S2, S1\textsubscript{asc}, S1\textsubscript{dsc}) where each S2 optical acquisition was paired with the temporally closest S1\textsubscript{asc} and S1\textsubscript{dsc} radar images. Each triplet thus comprises 14 channels: 10 for Sentinel-2, 2 for Sentinel-1 ascending (VV/VH), and 2 for Sentinel-1 descending (VV/VH). This provided a time series of triplets whose length varied with data availability. This series was then standardized to a fixed length of 16 triplets. If it contained fewer than 16 triplets, existing triplets were duplicated. If it contained more, it was reduced to the 16 dates closest to the ALS acquisition date. Since the reference image consists of the difference between two ALS images, each reference height change sample is associated with two such time series, one per acquisition date.

\subsubsection{Data augmentation and dataset imbalance}
\label{sec:augmentation}

A data augmentation protocol was applied during training to make full use of the dataset and to improve model generalization. At each training step, a tile was randomly selected from the dataset, and its associated time series of image triplets (S2, S1\textsubscript{asc}, S1\textsubscript{dsc}) were retrieved. The initial 100$\times$100-pixel tile at Sentinel resolution was then randomly cropped to a 32$\times$32-pixel image, followed by a random rotation (0$^\circ$, 90$^\circ$, 180$^\circ$, or 270$^\circ$) and a random flip (none, horizontal or vertical). The corresponding 1~m resolution reference was also extracted for the same area and went through the same cropping, rotation, and flipping operations, yielding two inputs of dimension 16$\times$14$\times$32$\times$32 (one per date) and a reference target of dimension 1$\times$320$\times$320 that remain perfectly aligned.

The dataset exhibited significant spatial imbalance, with tiles from the Vosges zone accounting for 92\% of the total training and validation dataset. To correct for this, each tile from an underrepresented zone was assigned a repetition factor proportional to the representation gap between its zone and the Vosges zone, capped at a maximum of 72. This 72 upper bound corresponds to the number of augmentation combinations of a tile. A 100$\times$100 pixel tile contains at least 9 non-overlapping 32$\times$32 pixel sub-regions. Combining them with the 4 rotation angles and 3 flip states gives only 8 distinct images per sub-region, as 4 of the 12 configurations are repeated. This gives 9 $\times$ 8 = 72 distinct combinations. Capping the repetition factor at this value limits the likelihood that two repetitions of the same tile receive an identical augmentation.

\section{Method}
\label{sec:method}

\subsection{Time normalization of the reference}
\label{sec:time_normalization}

Growth is notoriously difficult to predict. It represents a subtle signal, which can easily be concealed by noise. Moreover, the absolute growth between the two acquisitions is proportional to the time interval $\Delta t$. To predict it, the model would therefore have to guess this interval from the input images. Disturbance mapping does not face this issue, as a disturbance produces an abrupt decrease in height, whose amplitude does not depend on the time interval. Once a disturbance has occurred, the height remains stable (until regrowth begins).

We therefore transformed the reference $\dHref$ into a training target that remains independent of the time interval. For undisturbed pixels, the model does not predict the absolute growth, but an annual growth rate. To estimate this rate, the model can rely on the type, structure or development stage of the stand, which are visible in the Sentinel images. It therefore does not have to retrieve the growth amplitude only from the comparison of the two dates, which is difficult. Instead, it can infer the expected growth rate from the type of forest it observes. For disturbed pixels, the model still predicts the absolute height loss, as its amplitude does not depend on the time interval and is clearly visible between the two dates.

This formulation relies on two hypotheses. First, the annual growth rate is constant between the two acquisitions. Second, the height loss caused by a disturbance remains constant, as regrowth has not yet taken place. These hypotheses are reasonable for most of the intervals of our dataset (2 to 5 years), but become less valid for longer intervals, such as the 6 years of Jura-Doubs and the 7 years of Spincourt.

Formally, the reference $\dHref$ is transformed into a time-normalized reference $\dHtref$:

\begin{equation}
\dHtref =
\begin{cases}
\dHref & \text{if } \dHref \leq -5~\text{m} \\[2pt]
\dHref / \Delta t & \text{if } \dHref > -5~\text{m}
\end{cases}
\label{eq:time_norm}
\end{equation}

where $\Delta t$ is the time interval in years between the two ALS acquisitions. The threshold of $-5$~m separates disturbed pixels from undisturbed ones, which include growth, stable canopy and small height decreases.

The model output $\dHtpred$ is thus expressed in the same space as $\dHtref$: an annual rate above $-5$~m, and an absolute loss below. At inference, it is converted back into an absolute height difference, $\dHpred$:
\begin{equation}
\dHpred =
\begin{cases}
\dHtpred & \text{if } \dHtpred \leq -5~\text{m} \\[2pt]
\dHtpred \times \Delta t & \text{if } \dHtpred > -5~\text{m}
\end{cases}
\label{eq:inverse_norm}
\end{equation}

\subsection{SERA-D architecture}
\label{sec:architecture}

\begin{figure*}[t]
\centering
\includegraphics[width=\textwidth]{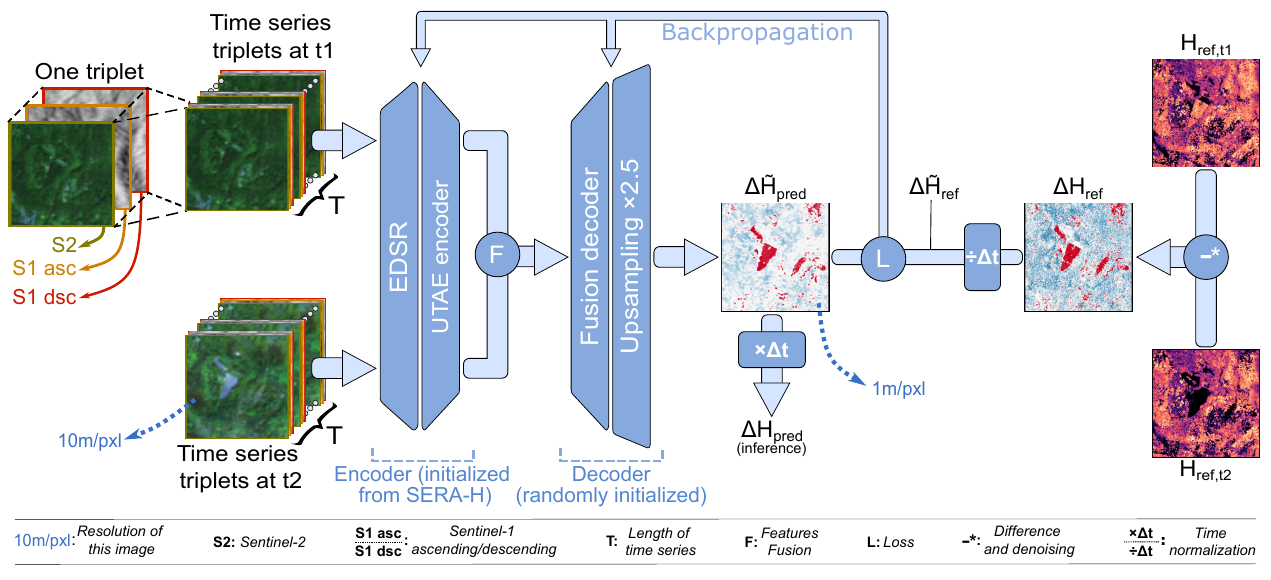}
\caption{\textbf{Overview of the SERA-D workflow.} The inputs are two Sentinel time series of image triplets, one for each ALS acquisition date. Both are processed by the same encoder (shared weights), made of the EDSR super-resolution module and the UTAE encoder, initialized from SERA-H. The features of the two dates are fused (F) by concatenation and decoded at 2.5~m by a randomly initialized fusion decoder. An upsampling module, combining bilinear interpolation and a residual refinement, then brings the prediction to 1~m. The model predicts a time-normalized height difference, $\dHtpred$. During training, it is compared through the loss (L) with the time-normalized reference $\dHtref$. This reference is obtained by subtracting the two ALS-derived CHMs ($H_{\mathrm{ref},t_1}$ and $H_{\mathrm{ref},t_2}$), applying the denoising protocol (\cref{sec:reference_data}), and dividing the change of undisturbed pixels by the time interval $\Delta t$ (\cref{sec:time_normalization}). The whole model is then updated by backpropagation. At inference, $\dHtpred$ is converted back into an absolute height difference, $\dHpred$, by multiplying it by $\Delta t$. Time normalization ($\div\Delta t$, $\times\Delta t$) only applies to undisturbed pixels ($> -5$~m).}
\label{fig:workflow}
\end{figure*}

The goal of SERA-D is to directly predict canopy height difference maps ($\dHpred$) at a resolution of 1~m from Sentinel data at a native resolution of 10~m. The architecture is based on a middle-fusion approach: the system takes as input two time series corresponding to the two acquisition dates. Each is processed by an encoder with shared weights (Siamese-like architecture) to project the data into a common latent space. The two resulting representations are then concatenated, allowing the decoder to compare the extracted structural features and generate the difference map at 2.5~m resolution. A final upsampling step, combining bilinear interpolation and a residual refinement, brings the output to its final resolution of 1~m, matching that of the reference. This architecture is detailed in \cref{fig:workflow}.

\subsubsection{SERA-H encoder}
\label{sec:encoder}

The main challenge associated with change prediction using deep learning lies in the scarcity of ALS revisits available as reference. To address this limited supervision, we adopted a transfer learning strategy, using a pretrained model capable of effectively encoding Sentinel imagery for high-resolution predictions. This pretraining is based on the SERA-H model \citep{boudras_sera-h_2026} designed to predict single-date canopy height with a super-resolution module (EDSR; \citealt{lim_enhanced_2017}) and a temporal attention encoder (UTAE; \citealt{fare_garnot_panoptic_2021}) capable of reconstructing height at a resolution higher than that of Sentinel. We thus adopted the structure of SERA-H up to the output of the UTAE's temporal attention, eliminating the final decoder to transform this model into an encoder for our input time series. This new encoder thus produces embeddings that constitute a rich representation already optimized for characterizing the vertical structure of forests. It is applied to the time series of both dates, with shared weights (Siamese-like architecture), yielding one set of features per date. This transfer avoids a large part of the initial training and lets the model focus on predicting canopy evolution rather than on learning forest textures. The encoder was not frozen: the whole model, including the pretrained encoder, was updated during training.

\subsubsection{Fusion and decoding}
\label{sec:fusion}

After the encoder, we obtain a set of features for each of the two dates. These features are fused by concatenation, at the bottleneck and at each level of the decoder through the skip connections (multi-scale middle fusion). This allows the decoder to compare the structural features of the two periods and to generate a time-normalized difference map at 2.5~m. To match the 1~m resolution of the reference, this map is upsampled by bilinear interpolation. A residual correction, computed from the decoder features and the upsampled prediction, is then added to refine it.

\subsection{Model training}
\label{sec:training}

The model was optimized with a Smooth L1 loss between the time-normalized prediction $\dHtpred$ and reference $\dHtref$. Pixels set to NaN by the denoising protocol (\cref{sec:reference_data}) were excluded from the loss. On these pixels, where the reference is not considered reliable enough, the model was therefore neither rewarded nor penalized. We used the Adam optimizer \citep{kingma_adam_2015} with a learning rate of $10^{-4}$ and a batch size of 4. A ReduceLROnPlateau scheduler reduced the learning rate by a factor of 0.1 whenever the validation loss failed to improve by at least $5\times10^{-3}$ for 7 consecutive epochs. Early stopping halted training if the validation loss failed to improve by at least $5\times10^{-3}$ for 15 consecutive epochs, with a maximum of 100 epochs. Training was performed on the Jean Zay supercomputer, using a node equipped with 1 NVIDIA Tesla V100 SXM2 32 GB GPU and 10 CPU cores (Intel Cascade Lake 6248). Training took about 29 hours.

\subsection{Evaluation}
\label{sec:evaluation}

\subsubsection{Inference}
\label{sec:inference}

To evaluate the model's performance, inference was performed on the whole 1~\kmsq{} of each test tile. As the model takes 32$\times$32-pixel inputs (320~m), each tile was divided into overlapping patches of this size. A new patch starts every 240~m, so that adjacent patches overlap by 80~m. To limit edge effects of the model, the outer 26~m of each predicted patch were discarded, and the remaining overlapping predictions were averaged to smooth the transitions between patches. As described in \cref{sec:time_normalization}, the model predicts the time-normalized height difference $\dHtpred$: an annual rate for undisturbed pixels, and an absolute height loss for disturbed ones. As the evaluation was performed on absolute height differences, this prediction was converted back into $\dHpred$ using the time interval $\Delta t$ of each tile.

\subsubsection{Regression metrics}
\label{sec:regression_metrics}

The analysis of the results focused exclusively on forested areas. In France, they were defined from the official mask of BD Forêt v2 (IGN). In Denmark, they were defined as the pixels classified as broadleaved or coniferous in the 2018 Dominant Leaf Type layer of the Copernicus Land Monitoring Service (Supplementary~\ref{sec:supp_als}). As explained in \cref{sec:reference_data}, only disturbance metrics were computed in Denmark. Regression accuracy of $\dHpred$ against $\dHref$ was assessed using the mean absolute error (MAE) and the root mean square error (RMSE), computed over all forest pixels where the reference is valid (not NaN). We also computed the weighted absolute percentage error (WAPE), defined as the sum of absolute errors divided by the sum of absolute reference values. We computed a specific WAPE for growth, using only the pixels where both the reference and the prediction exceed 0.5~m, to avoid the noise around zero. Similarly, the WAPE on height losses was computed only on pixels where both the reference and the prediction show a height loss of at least 5~m. These two metrics measure the magnitude error when the model and the reference agree on the type of change. Missed and false disturbances were assessed with the disturbance metrics described below.

\subsubsection{Disturbance metrics}
\label{sec:disturbance_metrics}

\begin{figure*}[t]
\centering
\includegraphics[width=0.8\textwidth]{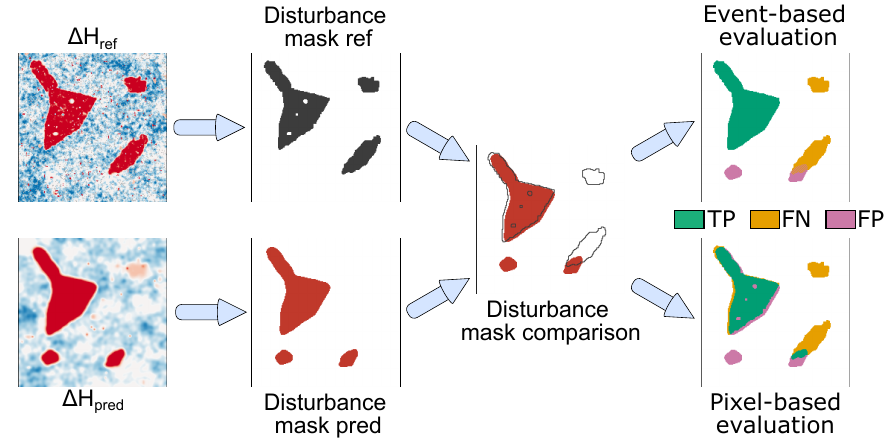}
\caption{\textbf{Disturbance evaluation protocol.} Disturbance masks are extracted from the reference $\dHref$ and the prediction $\dHpred$ with the protocol described in \cref{sec:disturbance_metrics}, giving the Disturbance mask ref and the Disturbance mask pred. The two masks are then overlaid in the Disturbance mask comparison (filled: prediction; outline: reference). In the Event-based evaluation, each event is classified as a whole: the events of a group with an IoU of at least 25\% are true positives, and the others are false negatives (reference) or false positives (prediction). In the Pixel-based evaluation, each pixel is classified individually.}
\label{fig:evaluation}
\end{figure*}

To construct a disturbance mask from our maps of $\dHpred$, we applied the same thresholding and morphological filtering used to identify disturbances during reference construction (\cref{sec:reference_data}; \cref{sec:supp_reference}). First, pixels with a height loss of at least 5~m were marked as disturbed, giving a binary mask. This mask was then regularized by a morphological opening and closing with a 3$\times$3 pixel kernel. Only disturbed patches of at least 10~\msq{} were retained. Finally, a forest mask was applied: every disturbance event that intersects it was kept entirely, so that disturbances at the forest edge were not truncated. This protocol was applied identically to both the prediction and the reference. To evaluate the quality of the resulting disturbance masks at 1~m resolution, we adopted two complementary approaches based on precision, recall, and the F1-score.

\paragraph{Pixel-based evaluation}
This evaluation measures how well the model maps the disturbed area. The predicted and reference masks are compared pixel by pixel, and as each pixel covers 1~\msq{}, counting pixels amounts to measuring areas. A pixel disturbed in both masks is a true positive (TP). A pixel disturbed only in the prediction is a false positive (FP), and a pixel disturbed only in the reference is a false negative (FN). Precision is thus the share of the predicted disturbed area that is correct, and recall the share of the reference disturbed area that is detected by the model.

\paragraph{Event-based evaluation}
This evaluation measures how many disturbance events the model detects, regardless of the exact delineation of their boundaries. An event is defined as a group of disturbed pixels at 1~m resolution, connected under 8-connectivity. Predicted and reference events that overlap are grouped together, transitively, so that a group can contain several events from each mask. A group is considered a match if the intersection over union (IoU) between its predicted and reference pixels is at least 25\%. This threshold is lower than the 50\% commonly used in object detection, to account for the 10~m resolution of the input images. For a 10$\times$10~m disturbance (100~\msq{}), a prediction shifted by 3~m in each direction still reaches an IoU of about 30\%, while it would be rejected with a 50\% threshold. All disturbance events of a matched group are counted as correct, representing the true positives. A disturbance event that belongs to an unmatched group (IoU $<$ 25\%), or that overlaps no event of the other mask, is counted as an error: a false positive if it is a predicted event, and a false negative if it is a reference event (\cref{fig:evaluation}). Precision is the share of predicted events that are correct, and recall is the share of reference events that are detected by the model.

\subsection{Experiments}
\label{sec:experiments}

\subsubsection{Comparison with existing products}
\label{sec:comparison}

\begin{table*}[t]
\centering
\footnotesize
\renewcommand{\arraystretch}{1.15}
\begin{tabularx}{\textwidth}{L{2.4cm} L{2.6cm} L{1.4cm} L{2.3cm} L{1.9cm} Y}
\toprule
\textbf{Product} & \textbf{Input data} & \textbf{Resolution} & \textbf{Output} & \textbf{Compared for} & \textbf{Disturbance extraction} \\
\midrule
GFC \newline \citep{hansen_high-resolution_2013} & Landsat & 30~m & Annual tree cover loss & Disturbances & Union of the annual disturbance masks between the two ALS dates \\
\lightrule
EFDA \newline \citep{viana-soto_european_2025} & Landsat & 30~m & Annual disturbances & Disturbances & Union of the annual disturbance masks between the two ALS dates \\
\lightrule
deadtrees.earth \newline \citep{mosig_sub-pixel_2026, mosig_deadtreesearth_2026} & Sentinel-2 & 10~m & Annual tree cover fraction & Disturbances & Tree cover loss $\geq$ 20\% \\
\lightrule
FORMSpoT \newline \citep{schwartz_formspot_2025} & SPOT-6/7 & 1.5~m & Annual canopy height (France) & Disturbances & Disturbances from height difference (protocol of the study) \\
\lightrule
FORMS-T \newline \citep{schwartz_retrieving_2025} & Sentinel-1, Sentinel-2 & 10~m & Annual canopy height (France) & Growth, disturbances & Disturbances from height difference (SERA-D protocol) \\
\lightrule
ECHOSAT \newline \citep{pauls_echosat_2026} & Sentinel-1, Sentinel-2, ALOS PALSAR-2, TanDEM-X (DEM and forest map) & 10~m & Annual canopy height (global) & Growth, disturbances & Disturbances from height difference (SERA-D protocol) \\
\bottomrule
\end{tabularx}
\caption{\textbf{Existing products compared with SERA-D.} For each product, we give the input data, the resolution and type of its output, the part of the evaluation in which it is compared (growth, disturbances or both), and the process applied to derive a disturbance mask for our evaluation (\cref{sec:disturbance_metrics}).}
\label{tab:products}
\end{table*}

We compared SERA-D with six existing products (\cref{tab:products}). For growth, we compared it with FORMS-T and ECHOSAT, which both produce annual canopy height time series with a biophysically plausible evolution. To compare disturbances, we used two types of products. The first type, GFC, EFDA and deadtrees.earth, directly maps disturbances or tree cover loss. The second type, FORMSpoT, FORMS-T and ECHOSAT, provides canopy height maps, from which we derived disturbances by comparing the maps of the two dates, following the protocol of the corresponding study when available; otherwise, we applied the SERA-D protocol (\cref{sec:disturbance_metrics}). For deadtrees.earth, we selected the tree cover loss threshold that maximizes the pixel-based F1-score, which was 20\%. Each product was compared on the test zones over the periods it covers. For the annual height products (FORMS-T, FORMSpoT and ECHOSAT), we used the two maps matching the years of the two ALS acquisitions, and for the annual disturbance products (GFC, EFDA and deadtrees.earth), all years between them.

\subsubsection{Ablation study}
\label{sec:ablation_setup}

We conducted an ablation study to measure the contribution of each component of our approach (\cref{tab:ablation_variants}). Each variant differs from a baseline model by a single factor. All models share the same training settings and were evaluated on the same test reference, which retains every disturbance down to 10~\msq{}.

\begin{table*}[t]
\centering
\footnotesize
\renewcommand{\arraystretch}{1.15}
\begin{tabularx}{\textwidth}{L{3.5cm} Y Y}
\toprule
\textbf{Variant} & \textbf{Change from the baseline} & \textbf{Purpose of the comparison} \\
\midrule
No pretraining & Random initialization instead of SERA-H weights & Gain of the pretraining \\
\lightrule
S1-only & Sentinel-1 time series only & \multirow{2}{=}{Contribution of each sensor} \\
S2-only & Sentinel-2 time series only & \\
\lightrule
Super-resolution $\times$8 & EDSR upsampling factor of 8 instead of 4 & Effect of increasing the EDSR upsampling factor \\
\lightrule
No time normalization & Trained on $\dHref$ instead of $\dHtref$ & Benefit of the time-normalized reference \\
\lightrule
Minimum disturbance size & 10 (baseline), 50, 100, 150, 300, 500 and 900~\msq{} & Balance between precision and recall \\
\bottomrule
\end{tabularx}
\caption{\textbf{Variants of the ablation study.} For each variant, we give the change from the baseline and the purpose of the comparison. Each variant differs from the baseline by a single factor. All variants are trained with a minimum disturbance size of 10~\msq{} in the reference, except in the last experiment, where this size varies.}
\label{tab:ablation_variants}
\end{table*}

The last experiment addresses the minimum disturbance size. After denoising, reference patches were considered reliable from 10~\msq{}, well below the 100~\msq{} footprint of a Sentinel pixel. Training the model to reproduce such small events may encourage it to hallucinate disturbances, and thus increase false positives. Reference patches smaller than the threshold were set to NaN rather than relabeled as undisturbed, so that they were ignored by the training loss. This threshold thus controls the balance between precision and recall. A larger threshold reduces false detections, at the cost of missing more small disturbances. The final model, called SERA-D in the following, uses a threshold of 100~\msq{} (\cref{sec:res_ablation}).

\section{Results}
\label{sec:results}

\subsection{Overview of SERA-D predictions}
\label{sec:res_overview}

\begin{figure}[H]
\centering
\includegraphics[width=\linewidth]{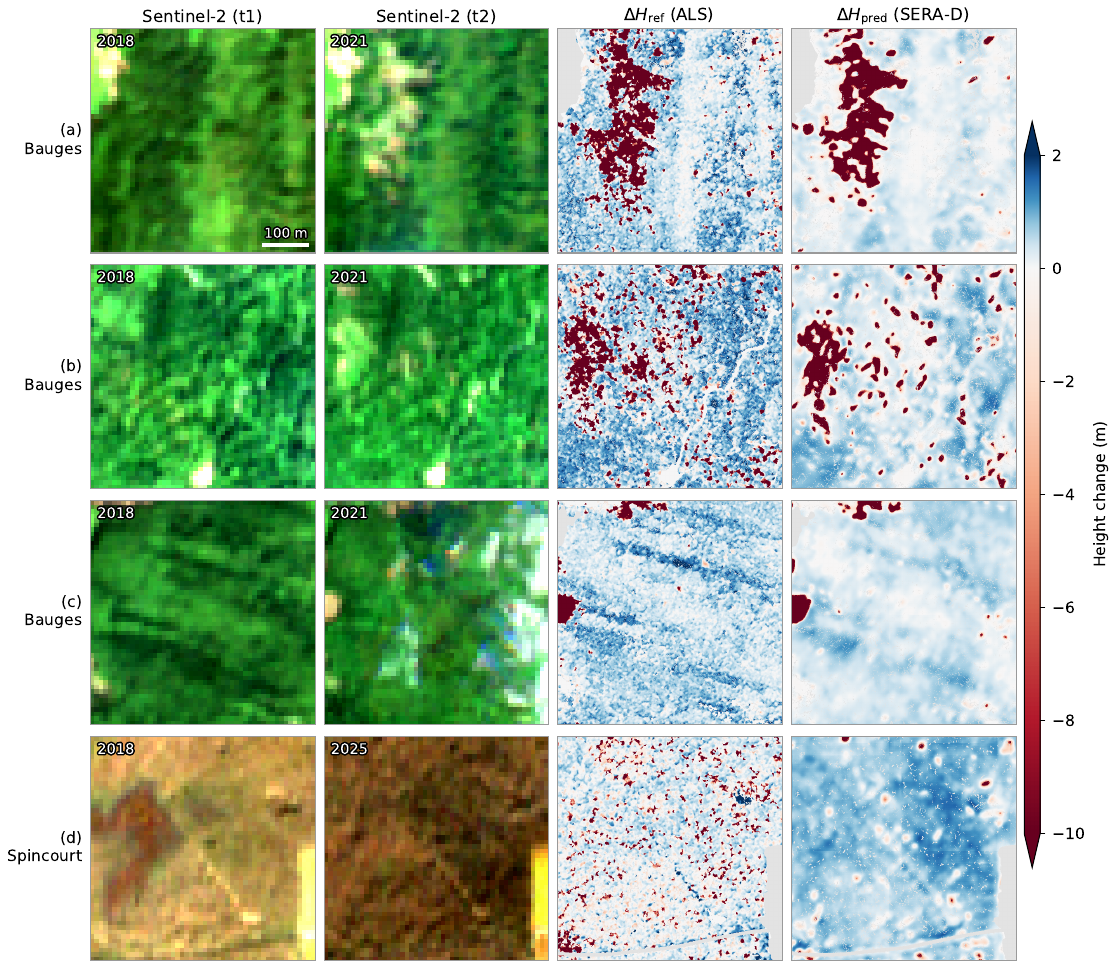}
\caption{\textbf{Examples of SERA-D predictions in the test zones.} For each example, the Sentinel-2 RGB images of the two dates are shown with the reference height difference derived from ALS ($\dHref$) and the height difference predicted by SERA-D ($\dHpred$), at 1~m resolution. (a, b) Large and small disturbances in Bauges. (c) Bands of stronger growth in Bauges. (d) Spincourt, with leaf-off acquisitions and an interval of about 7 years. Gray areas are non-forest pixels.}
\label{fig:examples}
\end{figure}

Large disturbances are well retrieved, at the right location (\cref{fig:examples}). Small and scattered height losses are more often missed, or predicted as rounded patches grouping several small disturbances. This is reflected in the disturbance metrics over the four French test zones. In the pixel-based evaluation, SERA-D reaches a precision of 0.58 and a recall of 0.39 (F1-score of 0.47), as the disturbed area is dominated by large disturbances. In the event-based evaluation, the recall drops to 0.10 (F1-score of 0.16), as small disturbances, which are the most numerous, are harder for the model to detect. When the model and the reference agree on a disturbance, the WAPE on height losses is 31\%.

For growth, SERA-D reproduces the spatial patterns of the reference, such as the bands of stronger growth in \cref{fig:examples}c, but in a smoothed form. The fine texture of the reference, at the scale of individual crowns, is not retrieved. Over all test zones, the MAE is 0.87~m, the RMSE 2.62~m, and the WAPE on growth 40\%. The most difficult case is Spincourt, where the interval between the two acquisitions reaches about 7 years (\cref{fig:examples}d). There, SERA-D predicts a stronger and more uniform growth than the reference, and misses most of the small scattered losses. These results are detailed in the following sections, for growth (\cref{sec:res_growth}) and disturbances (\cref{sec:res_disturbance}).

\subsection{Height growth}
\label{sec:res_growth}

The growth metrics of this section were computed only on undisturbed pixels, i.e., pixels above $-5$~m in both the reference and the prediction, and after aggregation by the median on grids of 10~m to 500~m. We present here the results in Bauges, the largest test zone covered by all products. There, SERA-D is the only product whose predicted growth is substantially correlated with the ALS reference (\cref{fig:growth_bauges}). The complementary results for all aggregation scales and test zones are given in Supplementary~\ref{sec:supp_growth}.

\begin{figure*}[t]
\centering
\includegraphics[width=0.8\textwidth]{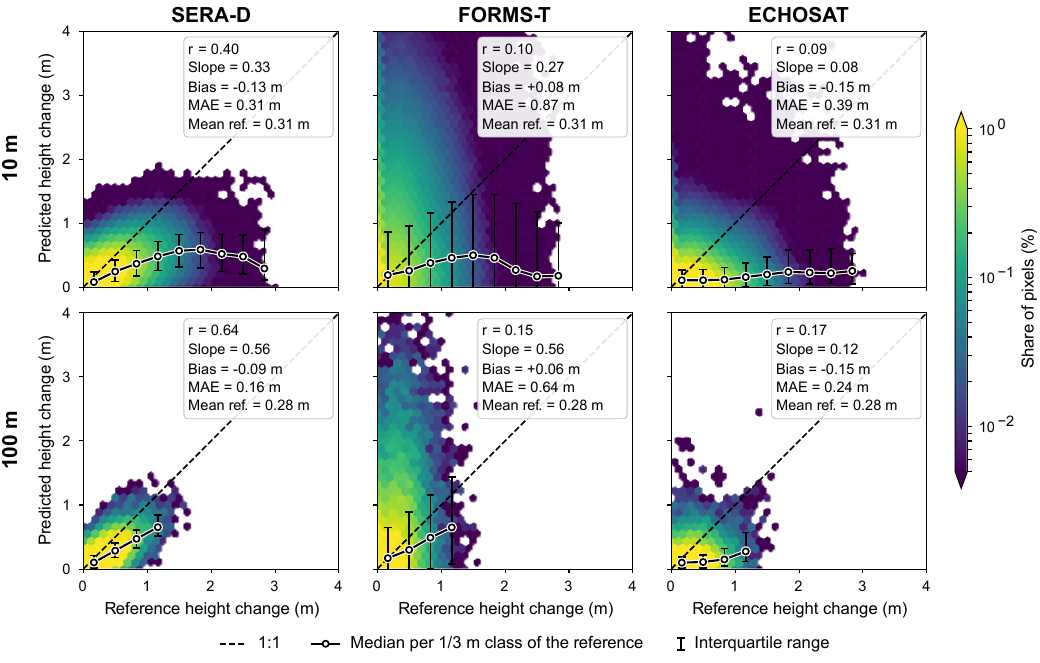}
\caption{\textbf{Growth predicted by SERA-D, FORMS-T and ECHOSAT against the ALS reference in Bauges, at 10~m (top) and 100~m (bottom).} Only undisturbed forest pixels are used, i.e., pixels whose height change is above $-5$~m in both the reference and the prediction. The maps are then aggregated by their median on 10~m and 100~m grids. At 10~m, FORMS-T and ECHOSAT are thus kept at their native resolution, while the reference and the SERA-D predictions are aggregated from 1~m. In the inset, $r$ is the Pearson correlation and ref. denotes the reference.}
\label{fig:growth_bauges}
\end{figure*}

For all models, aggregation of growth reduces the error, as it reduces the noise. However, only SERA-D shows a clear increase in correlation, from $r = 0.40$ at 10~m to $r = 0.64$ at 100~m aggregation. For FORMS-T and ECHOSAT, $r$ remains below 0.23 at all scales. At 250~m and 500~m aggregation, the reference growth no longer exceeds about 1~m, as local high growth values are smoothed out by the aggregation (Supplementary~\ref{sec:supp_growth}).

At 10~m, the median predicted by FORMS-T first follows the reference, although increasingly underestimating it, then levels off around 1.5~m of reference growth and decreases beyond, moving away from the 1:1 line. With aggregation to 100~m, the median curve becomes almost identical to that of SERA-D, and even slightly closer to the reference. The difference between the two models therefore mainly comes from the dispersion. FORMS-T predictions are noisy, with large interquartile ranges and a long tail of strong overestimation. As the axes start at 0~m, underestimations below zero are not shown, but given the position of its median, a similar spread is likely happening towards underestimation. This leads to the highest error among products (MAE of 0.87~m, for a mean reference growth of 0.31~m) and a positive bias (+0.08~m). Its correlation with the reference is low ($r = 0.10$). Aggregation reduces its error (MAE of 0.64~m at 100~m), but it remains the highest at all scales.

ECHOSAT predicts an almost constant growth value, with a median between about 0.1 and 0.25~m independent of the reference growth. Its slope is very low (0.08 at 10~m), and on average it strongly underestimates growth (bias of $-0.15$~m). Its error is lower than that of FORMS-T (MAE of 0.39~m) as its predictions remain close to the most frequent low growth values. However, its correlation with the reference is low at 10~m ($r = 0.09$), and aggregation only slightly improves it ($r = 0.17$ at 100~m).

SERA-D gives the lowest error and the highest correlation at all scales. At 10~m, its correlation is moderate ($r = 0.40$), and its MAE (0.31~m) remains of the same order as the mean reference growth. For low growth values, where most pixels are concentrated, its median is close to the reference. However, SERA-D underpredicts the highest growth values, and above $\approx 1.8$~m of reference height growth, its median predictions start to decrease. SERA-D therefore does not capture the highest local growth values at 10~m resolution. With aggregation, its results clearly improve ($r = 0.64$, slope of 0.56 and MAE of 0.16~m at 100~m), and its median increases steadily with the reference, but remains below the 1:1 line. This suggests that, with aggregation, SERA-D captures the variations of growth, but underestimates the growth amplitude.

The other test zones show the same ranking (Supplementary~\ref{sec:supp_growth}). In Barousse, SERA-D again shows the lowest error and the highest correlation, while FORMS-T and ECHOSAT remain weakly correlated with the reference ($r \leq 0.17$). In Chartreuse and Spincourt, where only SERA-D is available, its correlation reaches 0.75 and 0.53 at 100~m. As in Bauges, SERA-D generally underestimates the amplitude of growth, except for the high growth values of Spincourt.

Overall, SERA-D is the product with the lowest error on growth, and the only product with predictions showing a clear relationship with the reference, especially with aggregation. Since it follows the variations of growth, but generally underestimates their amplitude, its predictions are better suited to locate areas of high growth, particularly at aggregated scales, than to measure the exact growth of each pixel.

\subsection{Height loss from disturbances}
\label{sec:res_disturbance}

\subsubsection{Magnitude of the predicted losses}
\label{sec:res_magnitude}

\begin{figure}[t]
\centering
\includegraphics[width=\linewidth]{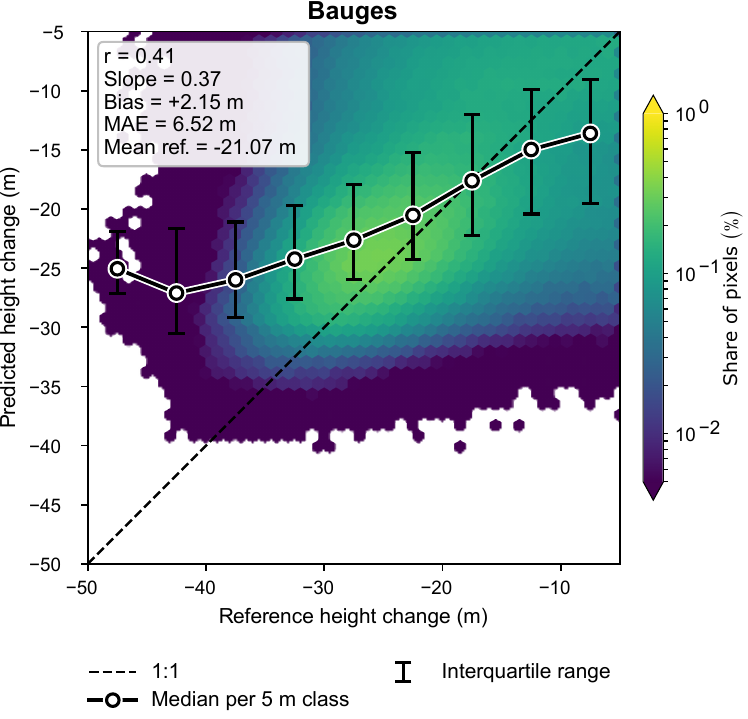}
\caption{\textbf{Predicted against reference height losses in Bauges.} Only the pixels disturbed in both the reference and the prediction, that is, with a height loss of at least 5~m, are shown. In the inset, $r$ is the Pearson correlation and ref. denotes the reference.}
\label{fig:loss_bauges}
\end{figure}

We first assess whether the predicted loss is close to the reference when a disturbance is correctly detected. Missed and false detections are evaluated in \cref{sec:res_by_size,sec:res_variability}. As for growth, the predicted losses in Bauges show a certain correlation with the reference ($r = 0.41$; \cref{fig:loss_bauges}), but remain noisy (WAPE = 30.9\%). The prediction underestimates the amplitude of the losses (slope = 0.37) and is biased (bias = +2.15~m): small losses are overestimated, and large losses underestimated. The other test zones show the same pattern of underestimation for large losses (Supplementary~\ref{sec:supp_magnitude}). The predicted loss magnitude is therefore noisy at the pixel level. We thus focus on the binary detection of disturbances, obtained with the thresholding process described in \cref{sec:disturbance_metrics}.

\subsubsection{Comparison with existing products by disturbance size}
\label{sec:res_by_size}

We compared the binary detection of SERA-D with the existing disturbance products in Bauges, representing the largest test zone covered by all products (\cref{tab:products}). The disturbance masks were computed at 1~m resolution, with a minimum disturbance size of 10~\msq{}. 

\begin{figure*}[t]
\centering
\includegraphics[width=\textwidth]{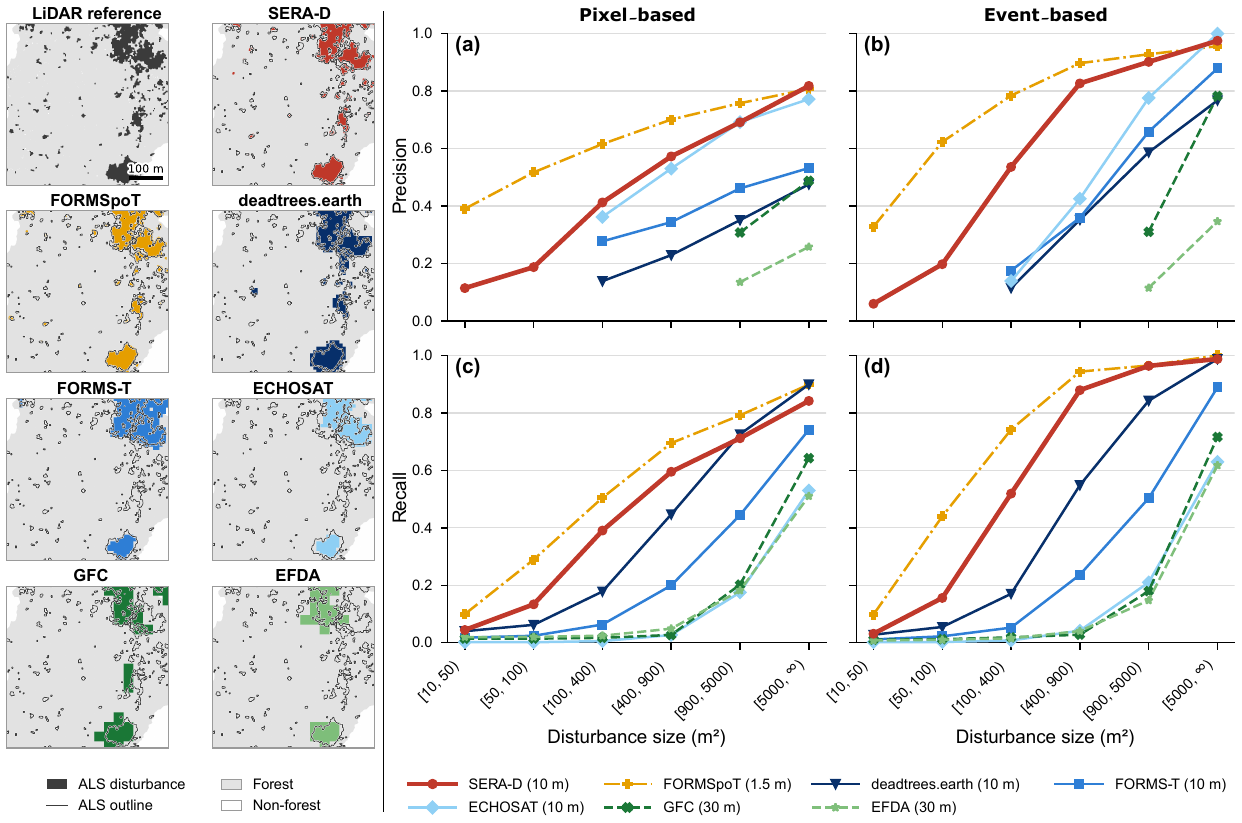}\caption{\textbf{Comparison of SERA-D with existing disturbance products in Bauges.} Left: example of disturbance maps from the ALS reference and from each product, over a subset of 500$\times$500~m . Reference disturbances are outlined in black on each product map, and forest areas are shown in gray. Right: precision (a, b) and recall (c, d) in the pixel-based (a, c) and event-based (b, d) evaluations, by disturbance size. Precision is computed by size of the predicted disturbances, and recall by size of the reference disturbances. For the 10~m and 30~m products, precision is only shown above their pixel size. The input resolution of each product is given in the legend.}
\label{fig:disturbance_bauges}
\end{figure*}

On the example maps (\cref{fig:disturbance_bauges}, left), FORMSpoT and SERA-D appear as the best products at detecting the reference disturbances. They are the only products able to retrieve part of the small and medium disturbances. The deadtrees.earth model also retrieves some medium disturbances, but fewer small disturbances. GFC, EFDA, FORMS-T and ECHOSAT mainly report large disturbances. This is expected for GFC and EFDA, given their 30~m resolution, but less so for FORMS-T and ECHOSAT, both based on 10~m Sentinel images.

The metrics (\cref{fig:disturbance_bauges}, right, c, d) confirm that FORMSpoT and SERA-D obtain the best event-based recall for small and medium disturbances. For small disturbances, FORMSpoT remains clearly better than SERA-D (0.44 against 0.16 between 50 and 100~\msq{}), as expected given its 1.5~m resolution input images. However, the performance gap is reduced as the disturbance size increases. For medium disturbances, SERA-D reaches 0.52 between 100 and 400~\msq{}, against 0.74 for FORMSpoT, and 0.88 between 400 and 900~\msq{}, against 0.94. For large disturbances, both models reach the same event-based recall. SERA-D thus approaches FORMSpoT from medium disturbances onwards, although its input images have a resolution of 10~m compared to 1.5~m.

Deadtrees.earth and FORMS-T only reach a substantial recall from medium-sized disturbances and onwards. For medium disturbances, they remain, however, clearly below SERA-D, although they rely on Sentinel images with the same input resolution. Deadtrees.earth reaches an event-based recall of 0.17 between 100 and 400~\msq{} and 0.55 between 400 and 900~\msq{}. FORMS-T performs slightly worse, with an event-based recall of 0.24 between 400 and 900~\msq{}. The recall of deadtrees.earth then increases quickly with the disturbance size, and it becomes equivalent to SERA-D and FORMSpoT above 5000~\msq{} (0.99).

ECHOSAT, EFDA and GFC only reach a substantial recall for large disturbances. For EFDA and GFC, this is expected given the size of a Landsat pixel (900~\msq{}). For ECHOSAT, this is not expected, as its 10~m pixels (100~\msq{}) should allow it to detect medium disturbances. Yet, its event-based recall remains at 0.04 between 400 and 900~\msq{}. Its training on GEDI heights, measured over footprints of about 25~m, and the temporal regularization used during training \citep{pauls_echosat_2026} may make it conservative in detecting losses. Even for large disturbances, ECHOSAT, EFDA and GFC remain well below the others. Between 900 and 5000~\msq{}, EFDA and GFC detect only 15\% and 18\% of the events, against 96\% for SERA-D and FORMSpoT. Above 5000~\msq{}, FORMSpoT, SERA-D, deadtrees.earth and FORMS-T detect almost all events (recall between 0.89 and 1.0). ECHOSAT, EFDA and GFC still miss about a third of disturbance events (recall between 0.62 and 0.72). EFDA and GFC detect spectral changes or tree cover loss, mainly from clear-cuts, and may therefore miss partial height losses, such as selective logging. Landsat-based products therefore struggle to capture a large share of the disturbances, even among large events.

In the pixel-based evaluation, the recall is generally lower than in the event-based evaluation, as even when a disturbance is detected, part of its area is missed. The ranking of the models remains the same in both evaluations, except for deadtrees.earth, which performs slightly better than SERA-D for large disturbances (0.73 against 0.71 between 900 and 5000~\msq{}, and 0.90 against 0.84 above 5000~\msq{}). Above 5000~\msq{}, FORMSpoT and deadtrees.earth detect as many events as SERA-D, but retrieve a larger part of their area. 

Regarding precision, qualitatively (\cref{fig:disturbance_bauges}, left), all models mostly predict disturbances at the right location, with few detections located far from the reference disturbances. The delineation differs strongly between models, with FORMSpoT and SERA-D following the boundaries of the disturbances most closely, with a slightly more detailed delineation for FORMSpoT. Although SERA-D uses 10~m input images, its 1~m output allows for a delineation of disturbances almost as spatially detailed as FORMSpoT. ECHOSAT predicts patches located inside the areas of disturbances, but with patches smaller than the reference disturbances. FORMS-T, deadtrees.earth, GFC and EFDA produce coarse predictions that all exceed the reference disturbances, which is at least partly explained by the size of their pixels (10~m or 30~m).

\begin{figure*}[b]
\centering
\includegraphics[width=\textwidth]{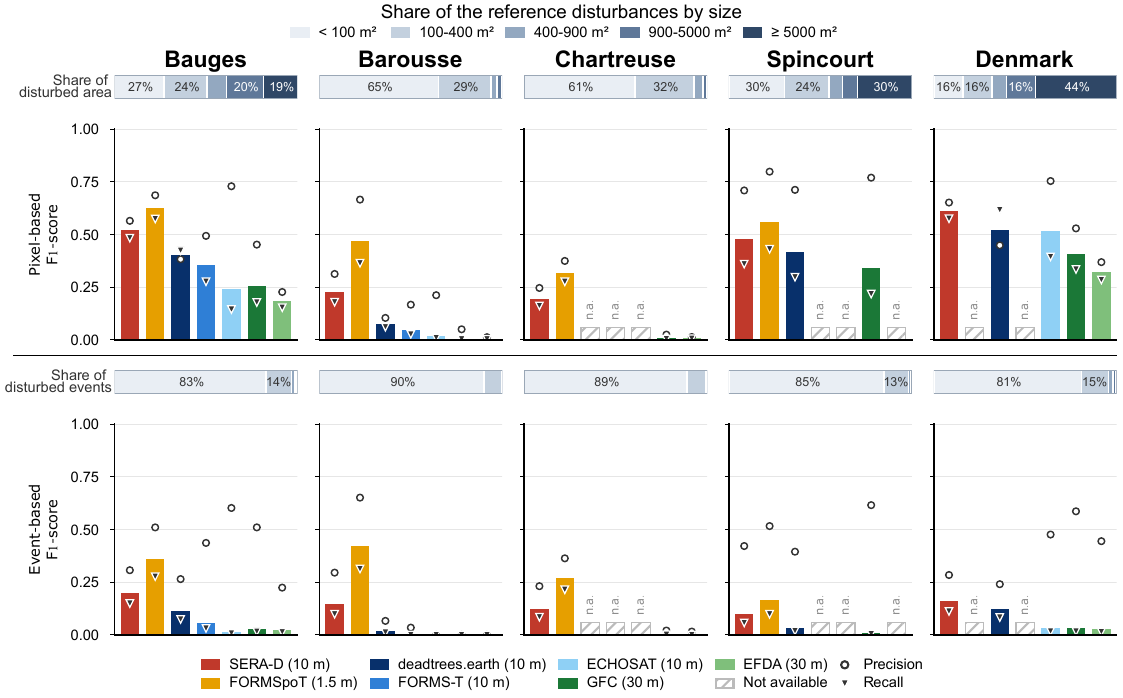}
\caption{\textbf{Disturbance detection scores of each product in the four French test zones and in Denmark.} Bars denote the F1-score in the pixel-based (top) and event-based (bottom) evaluations, with precision (circles) and recall (triangles). Hatched bars indicate products not available for a zone, either because of its dates or because the product only covers France. Above each zone, horizontal bars give the share of the reference disturbed area (top) and of the reference disturbance events (bottom) by disturbance size.}
\label{fig:disturbance_zones}
\end{figure*}

Quantitatively (\cref{fig:disturbance_bauges}, right, a, b), FORMSpoT and SERA-D remain the two best models. For the other products, deadtrees.earth, FORMS-T, ECHOSAT, GFC and EFDA, the ranking changes compared to the recall, showing a trade-off between recall and precision. FORMSpoT obtains the best results, followed by SERA-D, which performs as well for large disturbances (event-based precision of 0.98 for SERA-D against 0.96 for FORMSpoT above 5000~\msq{}). For small disturbances, the precision of SERA-D remains low (0.11 to 0.19 in the pixel-based evaluation), far from the performance of FORMSpoT (0.39 to 0.52). This is expected from the difference in spatial resolution, as SPOT images contain much more information at the scale of small disturbances, which allows a better prediction. For medium disturbances, SERA-D is more precise than the other Sentinel products. Between 100 and 400~\msq{}, its event-based precision reaches 0.54, against 0.11 to 0.18 for deadtrees.earth, FORMS-T and ECHOSAT. ECHOSAT reaches a precision close to that of SERA-D in the pixel-based evaluation, but remains much lower in the event-based evaluation, except for the largest disturbances. This high pixel-based precision supports the hypothesis of a conservative detection by ECHOSAT. FORMS-T follows, with a lower pixel-based precision for all disturbance sizes. Deadtrees.earth performs worse, with a precision closer to that of the Landsat products (EFDA and GFC). Even for large disturbances, its precision remains low (pixel-based precision of 0.48 against 0.82 for SERA-D above 5000~\msq{}), which explains its high pixel-based recall. GFC and finally EFDA obtain globally the lowest precision, which remains low even for the largest disturbances.

The comparison between the two evaluations shows two different behaviors. For medium disturbances, ECHOSAT tends to underestimate the disturbance size. Its predictions are mostly located inside reference disturbance patches, which gives a good pixel-based precision, but they are often too small to reach the 25\% IoU threshold used for event detection. The other models generally show the opposite behavior. Their predictions exceed the disturbances or delineate them imperfectly, which lowers their pixel-based precision, but this excess generally remains small enough to keep the IoU above this threshold, so that the events are still matched. This again highlights the importance of an accurate delineation of the disturbances to obtain a high precision in both evaluations.

Among the Sentinel and Landsat products, SERA-D offers the best balance between precision and recall, especially for small and medium-sized disturbances. Deadtrees.earth reaches a similar or higher pixel-based recall for large disturbances, but with a much lower precision. The Landsat-based products of EFDA and GFC miss many events, even among large disturbances. Only FORMSpoT, based on 1.5~m SPOT images, performs better, mainly for small disturbances. From medium towards larger sized disturbances, SERA-D approaches its performance, despite input images at 10~m.

\subsubsection{Variability across test zones}
\label{sec:res_variability}

\begin{table*}[b]
\centering
\footnotesize
\renewcommand{\arraystretch}{1.25}
\setlength{\tabcolsep}{3.5pt}
\begin{tabularx}{\textwidth}{L{3.3cm} *{4}{>{\centering\arraybackslash}p{1.25cm}} *{6}{>{\centering\arraybackslash}X}}
\toprule
 & \multicolumn{4}{c}{\textbf{Regression}} & \multicolumn{3}{c}{\textbf{Pixel-based}} & \multicolumn{3}{c}{\textbf{Event-based}} \\
\cmidrule(lr){2-5}\cmidrule(lr){6-8}\cmidrule(lr){9-11}
\textbf{Model} & \makecell{MAE\\(m)\,\down} & \makecell{RMSE\\(m)\,\down} & \makecell{WAPE\\loss\,\down} & \makecell{WAPE\\growth\,\down} & \makecell{P\\\up} & \makecell{R\\\up} & \makecell{F1\\\up} & \makecell{P\\\up} & \makecell{R\\\up} & \makecell{F1\\\up} \\
\midrule
Baseline & 1.07 & 2.89 & 32.4 & 41.1 & 0.398 & 0.432 & \textbf{0.414} & 0.146 & 0.155 & 0.150 \\
\lightrule
No pretraining & 1.75 & 3.93 & 37.4 & 43.7 & 0.162 & 0.387 & 0.229 & 0.061 & 0.089 & 0.073 \\
S1-only & \textbf{0.96} & \textbf{2.87} & 32.8 & 50.0 & \textbf{0.642} & 0.154 & 0.248 & \textbf{0.403} & 0.014 & 0.027 \\
S2-only & 1.46 & 3.55 & 35.1 & 43.9 & 0.215 & 0.420 & 0.285 & 0.085 & 0.127 & 0.102 \\
Super-resolution $\times$8 & 1.26 & 3.00 & 34.4 & 42.7 & 0.348 & \textbf{0.480} & 0.403 & 0.147 & \textbf{0.161} & \textbf{0.154} \\
No time normalization & 1.09 & 3.06 & \textbf{30.9} & \textbf{40.9} & 0.342 & 0.404 & 0.370 & 0.113 & 0.139 & 0.125 \\
\bottomrule
\end{tabularx}
\caption{\textbf{Ablation study.} Regression and disturbance detection metrics of the baseline and of the five variants, computed on the four French test zones against the denoised reference $\dHref$. All models are trained with a minimum disturbance size of 10~\msq{} in the reference. For each metric, the best value is shown in bold. WAPE values are given in \%. P: precision; R: recall. Arrows indicate whether lower ($\downarrow$) or higher ($\uparrow$) values are better.}
\label{tab:ablation}
\end{table*}

Despite a strong variability of the scores, SERA-D remains the best performing product after FORMSpoT in all French test zones (\cref{fig:disturbance_zones}). In Denmark, where FORMSpoT is not available, it obtains the highest scores, although it was applied without retraining and with a different ALS reference. The zones whose disturbed area is dominated by small disturbances (Barousse and Chartreuse) are the most challenging in the pixel-based evaluation. In these zones, only SERA-D and FORMSpoT detect a significant share of the disturbed area, which is consistent with the previous results. FORMSpoT stands out in these zones, as it benefits from its advantage on capturing small disturbances.

In the event-based evaluation, a larger share of small disturbances could be expected to lower the scores, as small disturbances are harder to detect. This is however not always the case. Spincourt has a smaller share of small disturbances than Barousse and Chartreuse (85\% against 90\% and 89\% of the events), but obtains the lowest event-based F1-score (0.10, against 0.15 and 0.12). Similarly, the Danish case has the smallest share of small disturbances (81\% of the events), but does not obtain the best event-based scores. Other factors may therefore explain these results, such as the forest type or the reference conditions (leaf-off ALS acquisitions and a 7-year interval in Spincourt, mismatched phenological periods in Denmark).

Despite low event-based scores, Spincourt reaches good pixel-based scores. This suggests that, although the training zones are mostly coniferous, the dominance of deciduous forests in Spincourt does not prevent SERA-D from detecting medium and large disturbances (\cref{fig:study_area}). This is less the case for small disturbances. Conversely, a majority of coniferous forests, as in the training zones, does not seem to favor a better detection: Barousse and Chartreuse obtain lower scores than Bauges, despite a larger share of coniferous forests. The forest type therefore seems less important, at least for the pixel-based metrics, than other factors such as the share of the disturbed area covered by large disturbances.

The two high mountain zones, Barousse and Chartreuse, obtain the lowest scores. This could suggest that steep slopes adversely affect the detection, for example through radar distortions or illumination effects in optical images. However, Bauges has topography similar to Barousse and Chartreuse (median of 26$^\circ$, against 30$^\circ$ and 28$^\circ$; \cref{fig:study_area}), but obtains much higher scores (pixel-based F1-score of 0.52 for SERA-D, against 0.23 and 0.20). Moreover, the flat zone of Spincourt does not obtain better scores than Bauges. Slope therefore does not seem to be a major factor.

\subsection{Ablation study}
\label{sec:res_ablation}

The ablation study shows that the SERA-H pretraining is essential (\cref{tab:ablation}). Without it, the pixel-based F1-score drops from 0.41 to 0.23, and the MAE rises from 1.07 to 1.75~m. The drop in precision (0.16 against 0.40) indicates that the model then predicts many false disturbances. Combining Sentinel-1 and Sentinel-2 also improves disturbance detection, as each sensor alone gives an unbalanced detection. S1-only reaches a high precision (0.64) but a very low recall (0.15), while S2-only shows the opposite behavior, with a low precision (0.22) and a high recall (0.42). Their pixel-based F1-scores (0.25 and 0.28) thus remain well below that of the baseline (0.41). S1-only even gives slightly lower MAE and RMSE (0.96~m and 2.87~m), as it predicts few disturbances, but its WAPE on growth is much higher (50.0\% against 41.1\%). The time-normalized reference also improves disturbance detection (pixel-based F1-score of 0.41 against 0.37, event-based F1-score of 0.15 against 0.12) and slightly reduces the RMSE (2.89~m against 3.06~m), while the other regression metrics remain similar. Finally, increasing the super-resolution factor to $\times$8 produces no clear gain: it increases recall (0.48 against 0.43), but lowers precision (0.35 against 0.40).

Varying the minimum disturbance size mainly shifts the balance between precision and recall (\cref{fig:min_size_training}). We selected 100~\msq{} for our final model used in all other results. This threshold gives the best pixel-based F1-score (0.47), with a much higher precision than lower thresholds (0.58 against 0.40--0.41), while its event-based F1-score remains close to the best one.

\section{Discussion}
\label{sec:discussion}

\subsection{Growth}
\label{sec:disc_growth}

At the pixel level, the absolute growth values predicted by SERA-D should be interpreted with caution. At 10~m, its MAE is of the same order as the mean reference growth (0.31~m in Bauges), with a moderate correlation ($r = 0.40$) and a low slope (0.33). Aggregation improves these results ($r = 0.64$ at 100~m), but growth remains underestimated, with a compressed amplitude (\cref{fig:growth_bauges}). This underestimation may be explained by the way the model is trained. As it predicts an annual growth rate (\cref{sec:time_normalization}), the model can associate the characteristics visible in Sentinel images, such as stand type, structure or location, with a growth rate. The model therefore learns the expected growth of a given type of stand, which allows it to distinguish forest patches with different growth. However, part of the growth variability between similar stands is not visible in the images, as it depends for example on local soil fertility, density or management. Climatic conditions, with more or less favorable years for growth, may also cause differences between zones and periods that the model cannot capture. Stands growing much faster or slower than similar ones are therefore pulled towards the expected value of their type. Statistically, by predicting an average value associated with each stand type, the model mechanically compresses the amplitude of its predictions.

\begin{figure*}[t]
\centering
\includegraphics[width=0.7\textwidth]{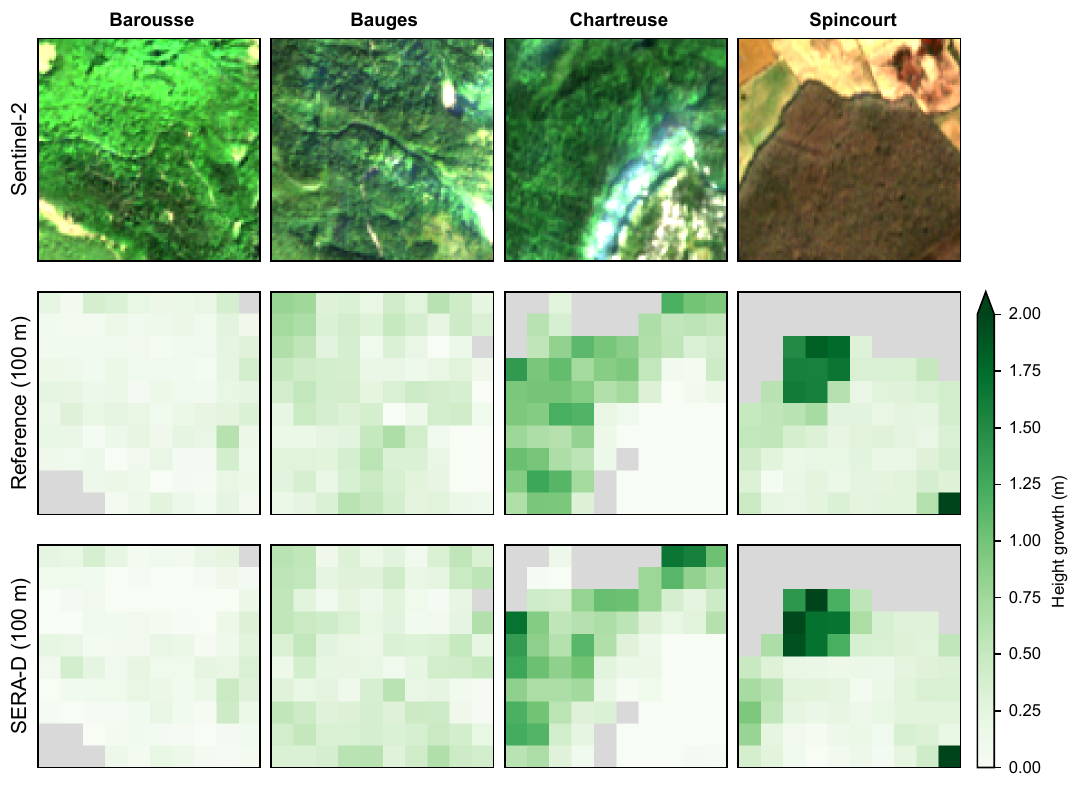}
\caption{\textbf{Examples of growth retrieved by SERA-D in the four test zones.} For each zone, a 1~km $\times$ 1~km tile is shown, with the Sentinel-2 RGB image (top), the reference growth (middle) and the growth predicted by SERA-D (bottom). Growth is aggregated by the median of the undisturbed forest pixels within each cell of a 100~m grid. Gray cells contain non-forest pixels, and the color scale is saturated above 2~m.}
\label{fig:growth_examples}
\end{figure*}

This effect is reinforced by the small number of high growth rates in the training data, which are dominated by low growth rates. The cases that would help the model to improve, in particular high growth rates, are thus drowned among cases of average growth rates. This pushes the model to lower its predictions of high growth rates, to limit its error when such a prediction would be wrong. The denoising protocol also contributes to it, as genuine growth above 1.10~m or 15\% per year was set to NaN. We chose this conservative threshold to avoid training the model on apparent growth caused by lateral crown expansion, at the cost of excluding part of the fastest-growing stands. In the same way, the noise of the reference also worsens the underestimation: the model can hardly distinguish high growth rates from noisy values, and tends to predict values close to the average to avoid errors. SERA-D growth is therefore primarily suitable for qualitative use, such as comparing forest patches or locating areas of high growth (\cref{fig:growth_examples}). For example, the high-growth patches of Chartreuse and Spincourt are retrieved at the right location, with a similar shape. A direct quantitative use of the growth values is not recommended, or only with some caution.

SERA-D nevertheless performs better than FORMS-T and ECHOSAT, for several possible reasons. FORMS-T derives growth from an intermediate time series of canopy height maps. Its aggregated medians are close to those of SERA-D, but its predictions remain very noisy, despite the temporal post-processing of the height series. This is consistent with the point raised by \citet{schwartz_retrieving_2025}, who found almost no correlation with ALS growth between 10 and 100~m. In their study, the growth signal of FORMS-T only became reliable at much coarser scales, with an $r^2$ of 0.60 at 5~km for stands between 10 and 15~m in height. For ECHOSAT, the temporal regularization applied to the intermediate height predictions probably constrains growth too strongly, which leads to an almost constant prediction. In contrast, SERA-D is trained directly on ALS height differences. This avoids the subtraction of two independent predictions, in which the errors of the two height maps add up in their difference. With height errors of about 3~m \citep{schwartz_retrieving_2025}, such a difference can hardly retrieve an annual growth below 1~m. In SERA-D, both dates are processed by the same encoder and compared by a single decoder, trained on the change itself. The model thus avoids accumulating the errors of an intermediate height prediction. Moreover, its encoder is pretrained to reproduce ALS canopy height patterns \citep{boudras_sera-h_2026}, which probably facilitated the learning of the growth signal. The ablation study shows that this pretraining is essential, as training from scratch strongly degrades the results (\cref{sec:res_ablation}).

However, this comparison has several limitations. First, it partly favors SERA-D, which is trained on ALS data processed with the same protocol as the reference used for evaluation. FORMS-T and ECHOSAT, in contrast, are trained on GEDI heights, measured over footprints of about 25~m, which differ from the ALS canopy height models used here as reference. Although this protocol aims to reduce noise, this naturally favors SERA-D. ALS, nevertheless, remains the most accurate reference available at the local scale, and the only one providing wall-to-wall revisit measurements at high resolution, which justifies its use. Second, the comparison covers only two mountainous zones (Bauges and Barousse), as FORMS-T and ECHOSAT are not available for the dates of the other test zones. Bauges is the largest test zone, which makes these results more robust, but the performance of the products in other contexts remains unknown. Finally, FORMS-T and ECHOSAT provide annual height maps, whose dates do not exactly match the ALS acquisitions, which may slightly penalize them.

More generally, the reference growth is probably noisy. Differences in acquisition conditions, point density and CHM processing between the two ALS campaigns add noise to the height difference. Even with perfect acquisitions and CHM production, the signal would remain noisy. As canopy height is seen from above, small horizontal changes of a tree, such as lateral crown growth or crown movement, appear as large vertical changes at the edge of the crowns. Our denoising protocol aims to limit these effects, but it cannot remove them completely, and it may also remove part of the real growth signal.

Several improvements could make growth estimates more reliable. First, the reference could be improved. Denser ALS acquisitions and the use of the same digital terrain model for both dates would reduce its noise. Longer intervals between acquisitions would increase growth compared to this noise, and more training data with young, fast-growing stands would help the model to learn high growth rates. Second, a loss weighting under-represented growth values could reduce the compression \citep{yang_delving_2021}. Such a weighting could, however, push the model towards high growth rates more often than they actually occur, and thus replace the underestimation by an overestimation of growth. Finally, since growth predictions are mainly usable at aggregated scales, a model could be trained to predict it directly at 25--50~m. The reference growth would then be aggregated to this resolution before training, instead of aggregating the predictions afterwards. This would reduce the noise of the reference and provide a cleaner signal to learn. However, at this resolution, the detection of disturbances would be strongly degraded, or even impossible to retrieve for small disturbances. Such a model would therefore be dedicated to growth only.

\subsection{Disturbance detection}
\label{sec:disc_disturbance}

\begin{figure*}[tbp]
\centering
\includegraphics[width=\textwidth]{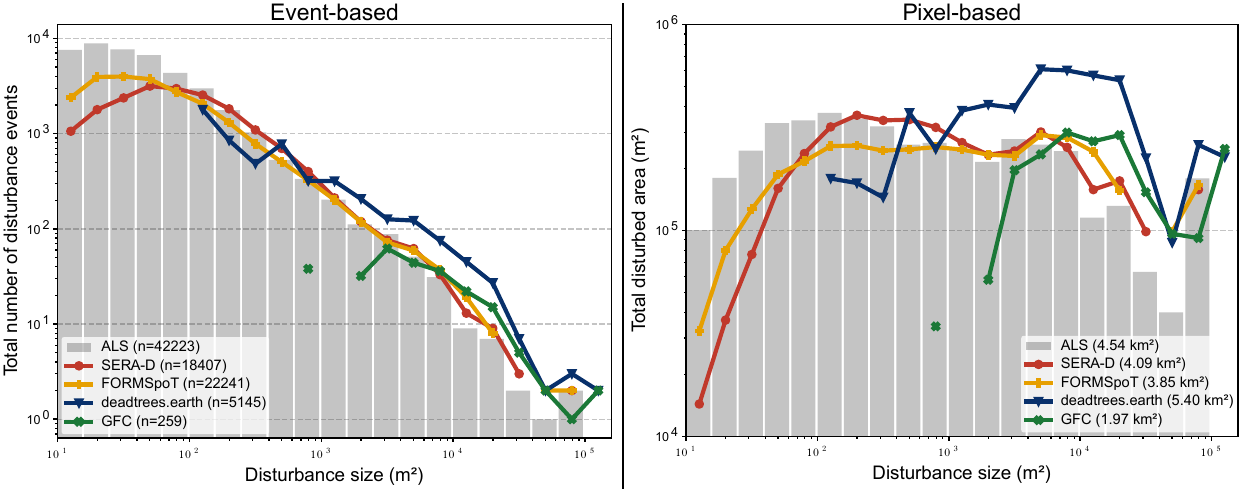}
\caption{\textbf{Size distribution of the disturbances in Bauges in the ALS reference (gray bars) and in the predictions of each product (lines).} Left: number of disturbance events; right: disturbed area per size class, on logarithmic scales. The legend gives the total number of events and the total disturbed area of each source.}
\label{fig:size_distribution}
\end{figure*}

As for growth, the amplitude of the height losses predicted by SERA-D remains uncertain at the pixel level, although it shows some correlation with the reference ($r = 0.41$ and WAPE of 31\% in Bauges; \cref{sec:res_magnitude}). The prediction compresses the losses towards typical values, probably for the same reasons as growth (slope of 0.37). SERA-D is therefore better used as a tool to detect and delineate disturbances. The predicted amplitude can still give an indication of disturbance severity, but it should be used with caution, as a relative rather than an absolute measure. 

Most disturbances are small in spatial extent, and many of them are missed by existing products. In the ALS reference of Bauges, 83\% of the disturbance events are smaller than 100~\msq{}, i.e., smaller than a Sentinel pixel, and they cover 27\% of the disturbed area (\cref{fig:size_distribution}). Almost 99\% of the events are smaller than 900~\msq{}, and they cover about 61\% of the disturbed area. Products at 30~m resolution (pixels of 900~\msq{}), such as GFC, can hardly detect these events and can therefore efficiently detect at most the remaining 39\% of the disturbed area. At 10~m, deadtrees.earth detects only a small share of the disturbances smaller than a Sentinel pixel. A large part of forest disturbances, in number and in area, is thus missed by current products. This motivates the development of models aimed at detecting small disturbances, a direction followed by FORMSpoT and SERA-D.

SERA-D partly meets this objective, with a performance that strongly depends on the disturbance size. Above 400~\msq{}, its predictions are reliable: in Bauges, its event-based recall reaches 0.92 and its precision 0.86 (\cref{fig:min_size_eval}). Its size distribution is also close to that of the reference, despite a slight overestimation, with 1,624 predicted disturbances against 1,367, covering 2.55~\kmsq{} against 2.30~\kmsq{} (\cref{fig:size_distribution}). SERA-D is therefore a reliable tool to map clear-cuts and other large disturbances. Below 100~\msq{}, its performance is much lower. Its event-based recall is 0.03 between 10 and 50~\msq{} and 0.16 between 50 and 100~\msq{}, with a precision of 0.06 and 0.20. In this size range, SERA-D predicts about three times fewer disturbances than the reference (11,333 against 35,081). The low precision at these sizes also shows that detecting such small disturbances creates false detections. This trade-off can be adjusted through the minimum disturbance size used during training (\cref{sec:res_ablation}): a larger area reduces false detections, at the cost of a lower recall for small disturbances. Despite these limits for small disturbances, the results of SERA-D remain notable, as these disturbances are smaller than a Sentinel pixel, and the other Sentinel- and Landsat-based products detect very few of them. False detections are not limited to small disturbances, and can also appear outside forests, although rarely. For a reliable count of disturbed areas, we therefore recommend applying a forest mask to the predictions, as done in our evaluation using the BD Forêt v2 in France and the Copernicus Dominant Leaf Type layer in Denmark.

SERA-D reduces the gap in disturbance mapping performance with FORMSpoT, yet without fully closing it. For all disturbance sizes, FORMSpoT remains clearly better (event-based recall of 0.28 against 0.15 in Bauges), mainly thanks to its 1.5~m resolution, which facilitates detection of the smallest disturbances. Above 400~\msq{}, the difference becomes small (event-based recall of 0.95 against 0.92, and precision of 0.91 against 0.86). Above this size, SERA-D therefore performs almost as well as FORMSpoT, despite input images with a much coarser resolution. However, FORMSpoT relies on SPOT-6/7 images, which are freely available over mainland France for French public and research institutions, through the national DINAMIS imagery program\footnote{\url{https://openspot-dinamis.data-terra.org/}}, but only commercially elsewhere. The SPOT-6/7 constellation is also reaching its end: SPOT-7 was lost following an in-orbit failure in March 2023, and SPOT-6, launched in 2012, has already exceeded its ten-year design lifetime. In contrast, SERA-D relies on Sentinel-1 and Sentinel-2 images, which are freely available worldwide and whose continuity is ensured by the Copernicus program.

\subsection{Transferability and large-scale use}
\label{sec:disc_transfer}

The Danish test case shows that SERA-D can be applied outside its training zones without retraining, at least for disturbance detection. Although this test involves another country and other ALS campaigns, with different sensors and acquisition conditions, SERA-D obtains the highest pixel-based and event-based F1-scores among the available products. This successful transfer of the model to a different country may be explained by two factors. First, the pretrained encoder has seen diverse forests. SERA-H was trained on canopy heights across France \citep{boudras_sera-h_2026, fogel_open-canopy_2025}, whose temperate forests share structural characteristics with temperate forests of many other countries \citep{ehbrecht_global_2021, de_conto_characterizing_2024}. The encoder was therefore exposed to a wide range of forest structures, even if the change data used to train SERA-D cover only five zones. Second, the change caused by a disturbance in Sentinel images, such as the loss of vegetation signal after a clear-cut, is probably similar from one forest to another. This suggests that SERA-D could be transferred to and used in other European temperate forests, provided that it is validated locally, especially in contexts that differ from this lowland test zone, such as high mountains.

Retraining or fine-tuning the model in another region would also require relatively little data. SERA-D reaches its final performance with only 25\% of its training set (Supplementary~\ref{sec:supp_train_size}). This low data requirement is probably due to the pretrained encoder. As it is already trained to retrieve canopy height from Sentinel images (SERA-H), the model mainly has to learn how to compare two dates. Including the 258 validation tiles, the final performance is reached with about 888~\kmsq{} of ALS revisit data. A relatively limited area of ALS revisit data is therefore enough to train an efficient model, provided that a pretrained canopy height model is available. To our knowledge, several European countries and regions already have revisit nationwide or statewide ALS coverages that could allow such a training. Besides data from Denmark, used in this study, Spain \citep{gaber_uncertainty-aware_2026} and the Netherlands \citep{shi_multi-temporal_2025} also provide ALS data from at least two acquisition dates over the same area, freely available for download.

A practical limitation of SERA-D pertains to the amount and timing of Sentinel data required. For each date, the model uses a time series of Sentinel-1 and Sentinel-2 images covering two months before and two months after the date of interest. This implies large storage and computation costs for large-scale applications, as well as a dependence on the availability of these time series. In cloudy regions, the number of usable Sentinel-2 images may be limited. Moreover, as images are needed up to two months after the middle of the season, disturbances can only be mapped at the end of the season, which prevents near-real-time monitoring. Finally, the harmonized Sentinel-2 archive used in this study only starts in March 2017, which prevents applications to earlier periods.

\section{Conclusion}
\label{sec:conclusion}

In this study, we present SERA-D, a deep learning model that directly predicts canopy height differences at 1~m resolution from Sentinel-1 and Sentinel-2 time series. Rather than comparing two independent height maps, the model is trained on the difference between two ALS acquisitions, and builds on a canopy height model pretrained on ALS data (SERA-H). It was trained on five zones with ALS revisits in France, and evaluated on four other French zones and on one zone in Denmark.

The amplitude of the predicted changes remains difficult to retrieve at the pixel level. For growth as for height losses, the predictions are correlated with the reference data, but their amplitude is underestimated. At 10~m, the correlation with the reference growth is moderate ($r = 0.40$ in Bauges), and it increases with aggregation ($r = 0.64$ at 100~m). The growth predicted by SERA-D is therefore better suited to qualitative use, such as locating areas of high growth, than to measuring the growth of each pixel.

SERA-D is more convincing for the detection of disturbances. In our test zones, it outperforms all the other products based on freely available Sentinel (deadtrees.earth, FORMS-T and ECHOSAT) and Landsat (EFDA and GFC) images, especially for small and medium disturbances: between 100 and 400~\msq{}, its event-based recall reaches 0.52, against 0.17 at most for the other products. Above 400~\msq{}, its performance approaches that of FORMSpoT, which relies on commercial 1.5~m SPOT-6/7 images, although FORMSpoT remains better for the smallest disturbances. SERA-D performance holds in Denmark for disturbance detection, where it was applied without retraining. Moreover, probably thanks to its pretraining, the model reaches its final performance with only about 888~\kmsq{} of ALS revisit data. This validation outside France, together with this relatively small data requirement, suggests that the ALS revisits available in several European countries could be used to train SERA-D across a wider range of forest types and conditions, and to extend its application to the European scale.

\section*{Funding and acknowledgements}

We are grateful to the Office National des Forêts (ONF) for providing ALS data, with coordination by Jérôme Bock. The Massif des Bauges LiDAR dataset was funded by ADEME through the GRAINE program (PROTEST project 1703C0069), the Jura-Doubs dataset by the Conseil Régional Bourgogne Franche-Comté, and the Chartreuse dataset by ONF, PNR de Chartreuse, and INRAE. We thank IGN for nationwide access to LiDAR HD data. This work was supported by the One Forest Vision Initiative (OFVi) and the AI4Forest project (ANR-22-FAI1-0002). We also acknowledge support from the Danish National Research Foundation through the Center for Remote Sensing and Deep Learning of Global Tree Resources (TreeSense, DNRF192). This work was performed using HPC resources from GENCI-IDRIS (Grants 2025-AD010114718R1, 2026-AD010114718R2 and 2027-AD010114718R3).

\section*{Data availability}

The code of SERA-D is available on GitHub at \url{https://github.com/ThomasBoudras/SERA-D.git}.

\section*{Declaration of generative AI in the writing process}

During the preparation of this work, the authors used Gemini, ChatGPT and Claude to assist in writing code and improving the manuscript's language and readability. After using these tools, the authors reviewed and edited the content as needed and take full responsibility for the content of the published article.

\bibliographystyle{elsarticle-harv}
\bibliography{references}

\onecolumn
\setcounter{section}{0}
\setcounter{table}{0}
\setcounter{figure}{0}
\setcounter{equation}{0}
\renewcommand{\thesection}{S\arabic{section}}
\renewcommand{\thetable}{S\arabic{table}}
\renewcommand{\thefigure}{S\arabic{figure}}
\renewcommand{\theequation}{S\arabic{equation}}
\renewcommand{\theHsection}{S\arabic{section}}
\renewcommand{\theHtable}{S\arabic{table}}
\renewcommand{\theHfigure}{S\arabic{figure}}
\renewcommand{\theHequation}{S\arabic{equation}}

\section*{Supplementary material}
\section{ALS revisit data and forest masks}
\label{sec:supp_als}

\begin{table}[htbp]
\centering
\footnotesize
\renewcommand{\arraystretch}{1.15}
\setlength{\tabcolsep}{3pt}
\begin{tabularx}{\textwidth}{L{2.0cm} L{1.35cm} Y >{\centering\arraybackslash}p{0.9cm} L{1.55cm} L{1.35cm} >{\centering\arraybackslash}p{1.15cm} L{1.25cm} L{1.45cm} >{\centering\arraybackslash}p{1.15cm}}
\toprule
 & & & & \multicolumn{3}{c}{\textbf{First acquisition (T1)}} & \multicolumn{3}{c}{\textbf{Revisit (T2)}} \\
\cmidrule(lr){5-7}\cmidrule(lr){8-10}
\textbf{Zone} & \textbf{Split} & \textbf{Relief and location} & \textbf{Area} & \textbf{Source} & \textbf{Date} & \textbf{Density} & \textbf{Source} & \textbf{Date} & \textbf{Density} \\
 & & & (\kmsq) & & & (pts/\msq{}) & & & (pts/\msq{}) \\
\midrule
Andaine & Train/Val & Plain, Normandy & 47 & ONF & Feb 2019 & 22 & LiDAR HD & Dec 2023 -- Mar 2024 & $>$10 \\
\thinrule
Jura-Doubs & Train/Val & Mountain, Jura & 108 & ONF & Aug 2016 & $>$10 & LiDAR HD & Aug -- Sep 2022 & $>$10 \\
\thinrule
Joux-Fresse & Train/Val & Mountain, Jura & 64 & ONF & Jun 2019 & 46 & LiDAR HD & Aug 2022 & $>$10 \\
\thinrule
Ragonne & Train/Val & Plain, north-east France & 6 & ONF & Mar 2020 & $>$10 & LiDAR HD & Jan 2022 & $>$10 \\
\thinrule
Vosges & Train/Val & Mountain, Vosges & 2554 & IGN & Feb 2020 & 5 & LiDAR HD & Jan -- Mar 2022 & $>$10 \\
\midrule[0.8pt]
Barousse & Test & High mountain, Pyrenees & 62 & ONF & Sep 2019 & 25 & LiDAR HD & Aug -- Sep 2021 & $>$10 \\
\thinrule
Bauges & Test & Mountain, Alps & 380 & Bauges Regional Natural Park & Sep 2018 & 13.5 & LiDAR HD & Jun -- Sep 2021 & $>$10 \\
\thinrule
Chartreuse & Test & High mountain, Alps & 130 & ONF & Sep 2016 & 20 & LiDAR HD & Jul -- Sep 2021 & $>$10 \\
\thinrule
Spincourt & Test & Plain, north-east France & 88 & ONF & Feb 2018 & 20 & LiDAR HD & Jan 2025 & $>$10 \\
\midrule[0.8pt]
Lolland-Falster & Test & Plain, southern Denmark & 313 & DHM & May 2018 & $\sim$8 & DHM & Apr 2023 & $\sim$8 \\
\bottomrule
\end{tabularx}
\caption{\textbf{Characteristics of the ALS revisit zones.} Split indicates whether the zone is used for training and validation (Train/Val) or for testing (Test). Relief and location give the dominant terrain type and the geographical position of each zone. Area corresponds to the total area of the 1~\kmsq{} tiles. Densities are those of the ALS point clouds at each date; values for LiDAR HD ($>$10~pts/\msq{}) and Denmark ($\sim$8~pts/\msq{}) are nominal and national average densities, respectively. LiDAR HD: national LiDAR HD program of IGN; DHM: Digital Elevation Model of Denmark (Danish national survey).}
\label{tab:als_sites}
\end{table}

The reference data are pairs of canopy height models (CHM) derived from ALS revisits of the same zone. We identified nine zones in France with ALS revisits, covering a total area of 3,439~\kmsq{}. One acquisition always comes from the national LiDAR HD program coordinated by the French National Institute of Geographic and Forest Information (IGN). Its point clouds have a density of at least 10 points/\msq{}, and the CHMs are provided pre-computed at 0.5~m resolution. They were downloaded as 1~km $\times$ 1~km tiles from the IGN portal (\url{https://geoservices.ign.fr/lidarhd}). The second acquisition comes from complementary airborne campaigns, including those managed by IGN and the National Forest Office (ONF). These campaigns have a density of at least 5 points/\msq{}, and their CHMs are provided at 1~m resolution. The zones with ALS revisits span diverse forest types and bioclimatic conditions, from lowland forests (e.g., Andaine) to mountainous terrain (e.g., Vosges, Chartreuse). While not exhaustive, this selection covers a substantial share of the landscapes found across France. Acquisition dates range from 2016 to 2025, and the time interval between the two acquisitions ranges from 2 to 7 years (see \cref{tab:als_sites}).

To assess the transferability of SERA-D, we used an independent test set in Denmark, located in Lolland-Falster. It consists of 313 tiles of 1~\kmsq{}. The reference relies on the Digital Elevation Model of Denmark (Danmarks Højdemodel, DHM), maintained by the Danish Agency for Climate Data (Klimadatastyrelsen). The DHM is updated by ALS on a five-year revisit cycle, each year covering about one fifth of the country. The test zone was covered by two acquisitions of this program, on 5 May 2018 and 4 April 2023. These two dates do not fall in the same phenological period, so this zone was only used to evaluate disturbance detection (\cref{sec:reference_data}). The point clouds were downloaded as 1~km $\times$ 1~km LAZ tiles from the Datafordeler portal (\url{https://datafordeler.dk}). CHMs were computed from the point classification at 0.5~m resolution and then downsampled to 1~m by max-pooling. Disturbances and evaluation metrics were defined as for the French test zones (\cref{sec:disturbance_metrics}). The Sentinel-1 and Sentinel-2 time series were built for the 2018 and 2023 growing seasons, following the same procedure as for the French test zones. SERA-D was applied on this zone without any retraining, and compared with the other products available over Denmark: ECHOSAT, deadtrees.earth, EFDA and GFC. FORMSpoT and FORMS-T only cover France and could not be included.

The evaluation was restricted to forest areas. In France, the forest mask was derived from the BD Forêt v2 (IGN), a vector map of forest formations produced by photo-interpretation. All formations were kept, except moorland and herbaceous formations (codes LA4 and LA6), which do not correspond to tree cover. In Denmark, where the BD Forêt is not available, we used the 2018 Dominant Leaf Type layer of the Copernicus Land Monitoring Service, at 10~m resolution. All pixels classified as broadleaved or coniferous were kept as forest. Both masks were rasterized to the 1~m grid of the reference. These two layers were also used to derive the forest types shown in \cref{fig:study_area}. As described in \cref{sec:disturbance_metrics}, a disturbance event that intersects the forest mask was kept entirely, so that disturbances at the forest edge were not truncated.

\FloatBarrier
\section{Reference construction}
\label{sec:supp_reference}

\begin{figure}[htbp]
\centering
\includegraphics[width=0.9\textwidth]{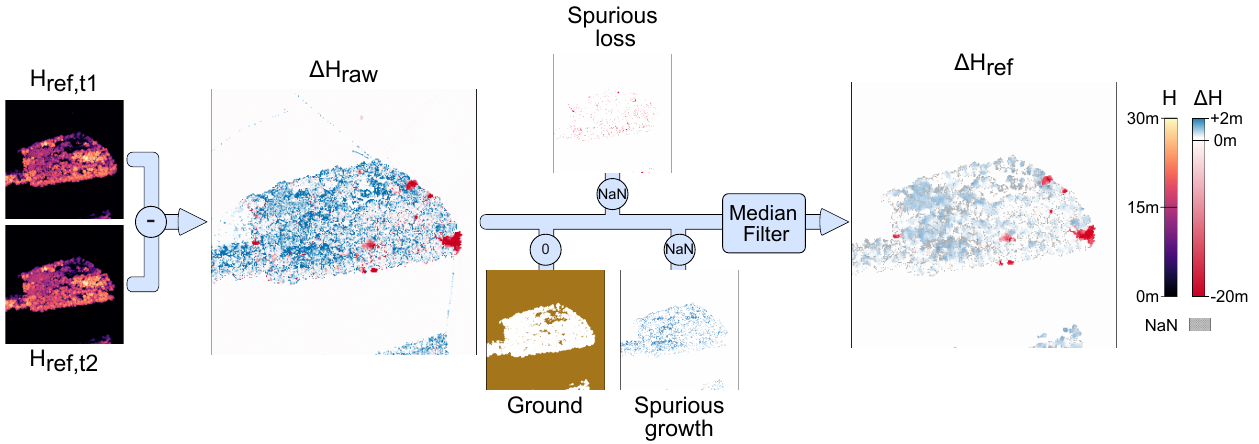}
\caption{\textbf{Denoising protocol of the reference height difference.} The two ALS-derived canopy height models $H_{\mathrm{ref},t_1}$ and $H_{\mathrm{ref},t_2}$ are subtracted to obtain the raw height difference $\dHraw$. Three masks are then computed from this raw map. In Ground, non-forest pixels below 5~m at both dates are set to 0. In Spurious loss, loss patches removed by morphological filtering or smaller than 10~\msq{} are set to NaN. In Spurious growth, pixels exceeding the annual growth thresholds of 1.10~m or 15\% per year are set to NaN. A 5$\times$5 median filter is then applied to the undisturbed forest pixels above $-5$~m to produce the denoised map $\dHref$. Some steps are not shown. Before differencing, the two CHMs are harmonized (\cref{sec:supp_raw}). After differencing, pixels higher than 50~m are set to NaN (\cref{sec:supp_denoising}). Heights ($H$) and height differences ($\Delta H$) are shown in meters, and NaN pixels in gray.}
\label{fig:denoising}
\end{figure}

This section describes how the reference canopy height difference $\dHref$ is built from the ALS revisits. Pairs of acquisitions are first selected according to their phenological period (\cref{sec:reference_data}). The two CHMs of each pair are then harmonized and subtracted, giving a raw height difference $\dHraw$ (\cref{sec:supp_raw}). This raw difference is finally denoised to obtain $\dHref$ (\cref{sec:supp_denoising}). The disturbance mask used during denoising is also used to extract disturbances for the evaluation (\cref{sec:disturbance_metrics}). \cref{fig:denoising} illustrates the whole protocol.

\subsection{From CHMs to raw height difference (\texorpdfstring{$\dHraw$}{Delta H raw})}
\label{sec:supp_raw}

The LiDAR HD CHMs are provided at 0.5~m resolution, and those of the complementary campaigns at 1~m. In Denmark, the CHMs were computed at 0.5~m from the classified point clouds, as described in \cref{sec:supp_als}. Before differencing, the LiDAR HD and Danish CHMs were therefore downsampled to 1~m using max-pooling, which preserves the canopy-top signal by retaining the maximum height value within each pooling window. The two CHMs were then harmonized. Negative heights were set to 0, and the $t_2$ CHM was co-registered to the $t_1$ CHM by an integer shift ($-1$, 0, or $+1$~m in $x$ and $y$) that minimizes the mean squared error. In France, water bodies were then masked using the IGN BD TOPO. Finally, in each zone, a few areas with obvious artifacts in the CHMs were manually masked to NaN. The raw height difference was then obtained by subtracting the earlier CHM from the more recent one: $\dHraw = H_{\mathrm{ref},t_2} - H_{\mathrm{ref},t_1}$.

\subsection{Denoising: from \texorpdfstring{$\dHraw$}{Delta H raw} to \texorpdfstring{$\dHref$}{Delta H ref}}
\label{sec:supp_denoising}

$\dHraw$ remains subject to noise, including differences in acquisition conditions, variations in point cloud density, and inherent scanning noise. We therefore applied a multi-step denoising protocol. First, pixels where either height exceeds 50~m were set to NaN. Second, to exclude non-forest variations such as crops, any valid pixel with a height of less than 5~m on both reference CHMs ($H_{\mathrm{ref},t_1}$ and $H_{\mathrm{ref},t_2}$) was set to zero.

Third, spurious height losses were removed. Slight variations, such as cut branches, differences in acquisition angle, or differences in leaf volume between the two revisits, can produce losses of several meters without corresponding to the actual disappearance of trees. We identified them by comparing two disturbance masks. The first is the initial mask, where every pixel with a height loss of at least 5~m is considered disturbed. The second is the filtered disturbance mask, derived from the first one by morphological opening and closing and removal of patches smaller than 10~\msq{} (\cref{sec:disturbance_metrics}). Loss pixels present in the initial mask but absent from the filtered mask were considered spurious, and were set to NaN in the difference map. Rather than assigning these pixels arbitrary values (e.g., 0), we masked them with NaN, so that they were ignored by the training loss.

Fourth, spurious height gains were removed. Canopy height models provide a top-down view of the forest, capturing the highest surface at each pixel. As most tree crowns expand laterally over time, 1~m pixels at the crown periphery that captured the ground or understory in the first acquisition now capture the crown surface in the second. From this top-down view, the change appears as an apparent height increase that can reach the magnitude of the tree's total height, even though no vertical growth has occurred. This horizontal growth can be substantial and may deserve a separate study. In our case, however, it acts as noise, as it can mislead the model about the vertical growth of the forest. To focus on vertical growth, we discarded pixels whose annual growth exceeds either 1.10~m or 15\%, i.e., $\dHraw > 1.10 \times \Delta t$ or $H_{\mathrm{ref},t_2} / H_{\mathrm{ref},t_1} > 1.15^{\Delta t}$ (with $\Delta t$ in years). These pixels were set to NaN.

Fifth, a 5$\times$5 median filter was applied to all undisturbed forest pixels ($\Delta H > -5$~m, including small negative changes) to smooth the growth signal. The resulting denoised map was the reference $\dHref$ used for training and evaluation.

\FloatBarrier
\section{Growth in all zones and at all aggregation scales}
\label{sec:supp_growth}

\begin{sidewaysfigure}
\centering
\includegraphics[width=\linewidth]{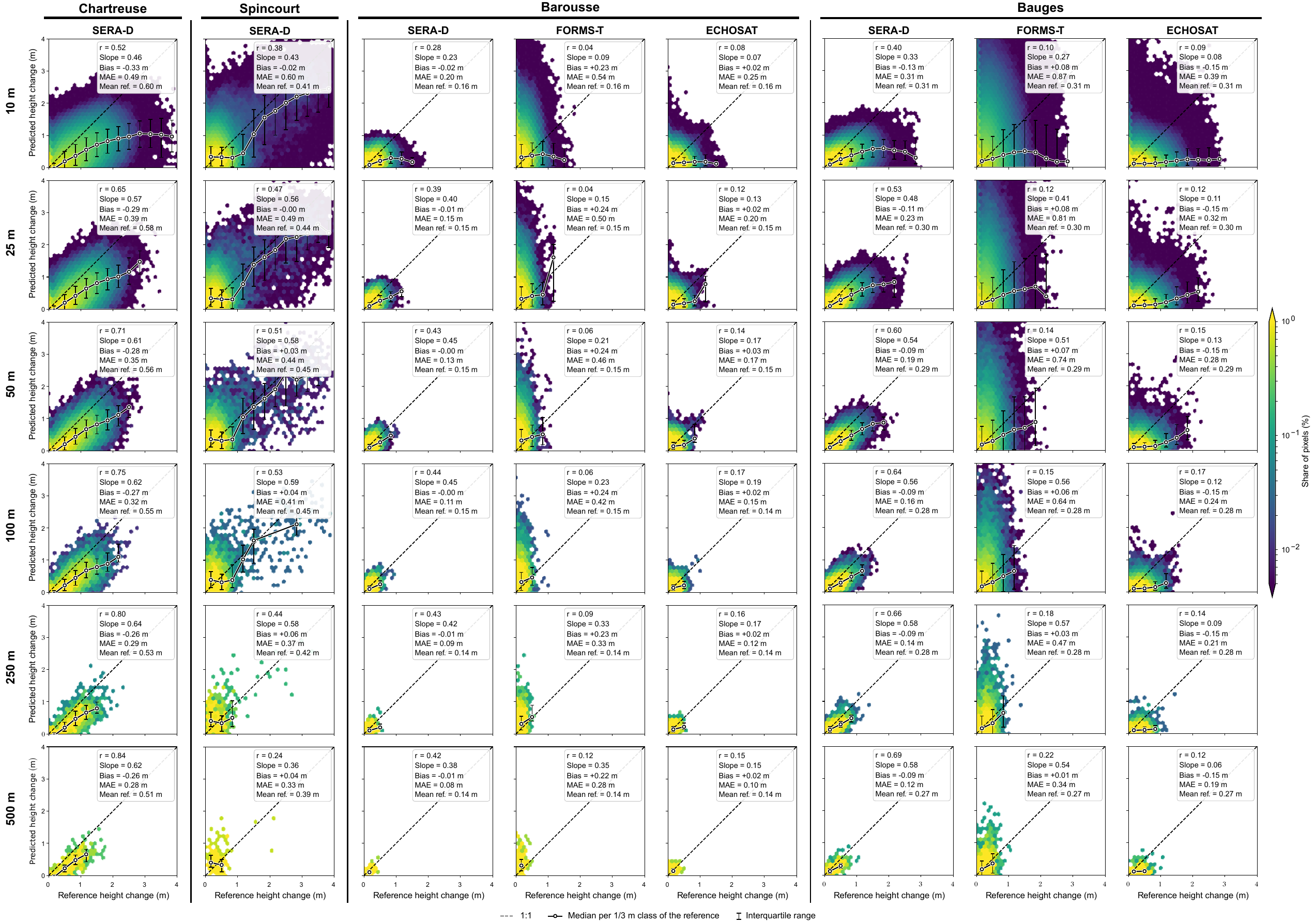}
\caption{\textbf{Growth predicted by SERA-D, FORMS-T and ECHOSAT against the ALS reference in the four French test zones, at all aggregation scales.} Columns give the test zones and the products available for each of them: FORMS-T and ECHOSAT only cover the dates of Barousse and Bauges. Rows give the aggregation scale, from 10~m to 500~m. As in \cref{fig:growth_bauges}, only undisturbed forest pixels are used, i.e., pixels whose height change is above $-5$~m in both the reference and the prediction. The maps are then aggregated by their median on a grid of each size. At 10~m, FORMS-T and ECHOSAT are kept at their native resolution, while the reference and the SERA-D predictions are aggregated from 1~m. In the inset, $r$ is the Pearson correlation and ref. denotes the reference.}
\label{fig:growth_all}
\end{sidewaysfigure}

The other test zones show results close to those of Bauges, except for the high-growth patches of Spincourt (\cref{fig:growth_all}). In Barousse, where the reference growth is lower (mean of 0.16~m), SERA-D again gives the lowest error and the highest correlation ($r = 0.28$ at 10~m and 0.44 at 100~m), while FORMS-T and ECHOSAT remain weakly correlated with the reference ($r \leq 0.17$). In Chartreuse and Spincourt, only SERA-D is available. In Chartreuse, SERA-D obtains its highest correlation ($r = 0.52$ at 10~m and 0.75 at 100~m). The same behavior as in Bauges is observed: with aggregation, SERA-D follows the variations of growth, but underestimates their amplitude, leading to a bias of $-0.33$~m at 10~m and $-0.27$~m at 100~m (for a mean reference growth of about 0.6~m). Spincourt shows a slightly different behavior ($r = 0.38$ at 10~m and 0.53 at 100~m). For growth values below about 1~m, SERA-D hardly follows the 1:1 line, and its median remains almost constant at about 0.3~m. However, in this zone, high growth values are spatially grouped in forest patches. They therefore remain even at 100~m, much more than in the other zones. SERA-D follows these high growth values rather well, at 10~m as well as at 100~m. However, at 500~m, most of them are absorbed by the aggregation. Only low growth values remain, which SERA-D predicts less well, and its correlation therefore decreases ($r = 0.24$).

\FloatBarrier
\section{Magnitude of height losses in the other test zones}
\label{sec:supp_magnitude}

\begin{figure}[htbp]
\centering
\includegraphics[width=\textwidth]{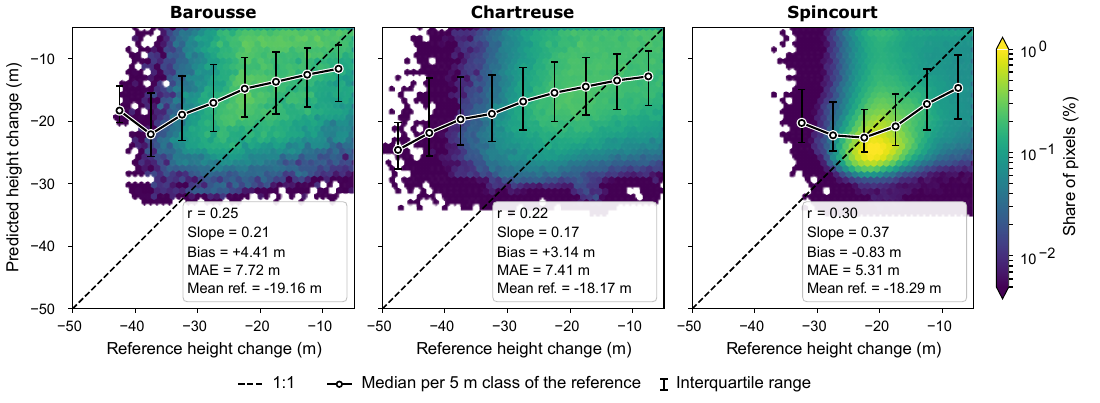}
\caption{\textbf{Predicted against reference height losses in Barousse, Chartreuse and Spincourt.} As in \cref{fig:loss_bauges}, only the pixels disturbed in both the reference and the prediction are shown, i.e., with a height loss of at least 5~m in both.}
\label{fig:magnitude_all}
\end{figure}

As in Bauges, the predicted losses are compressed in the other test zones: small losses are overestimated, and large losses underestimated (\cref{fig:magnitude_all}). The noise is similar in Spincourt (WAPE = 29.0\%), but higher in the high mountain zones of Barousse and Chartreuse (WAPE of about 40\%, $r \leq 0.25$). The apparent bias of each zone mainly reflects its distribution of losses. In Barousse and Chartreuse, where losses larger than 30~m are frequent, losses are mostly underestimated. In Spincourt, where they rarely exceed 30~m, they are mostly overestimated.

\clearpage 
\section{Disturbance detection by size}
\label{sec:supp_by_size}

\begin{figure}[htbp]
\centering
\includegraphics[width=\textwidth]{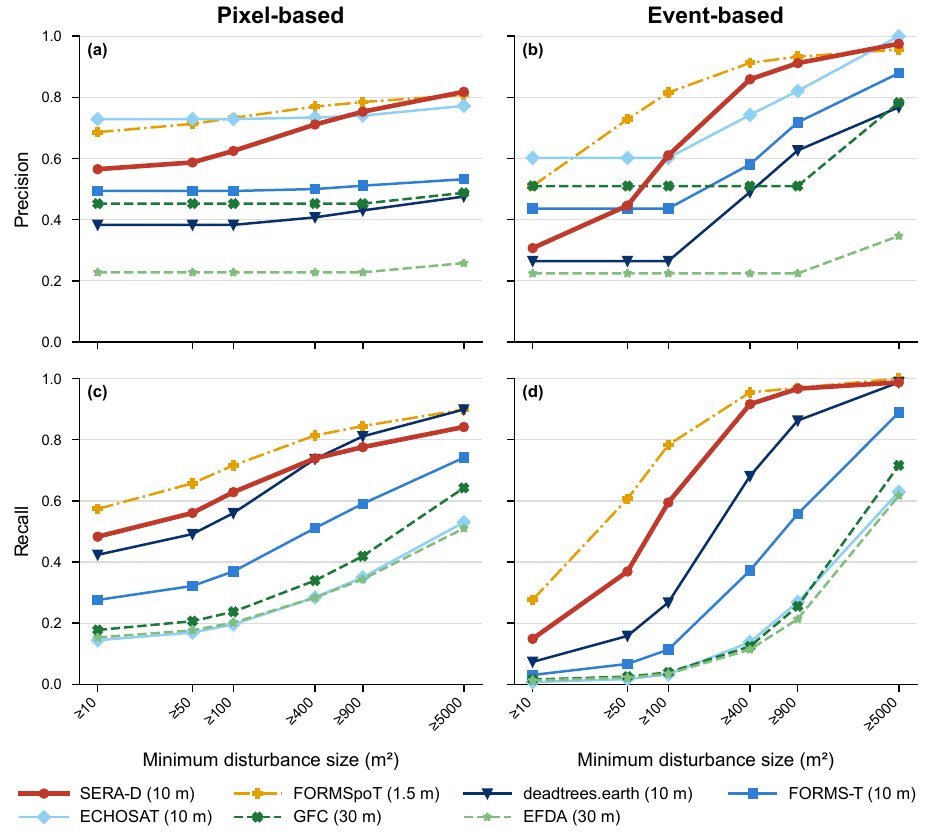}
\caption{\textbf{Precision and recall of each product in Bauges as a function of the minimum disturbance size used in the evaluation.} For each minimum size, precision is computed only on the predicted events at least this large, and recall only on the reference events at least this large, as in \cref{fig:disturbance_bauges}. (a, c) Precision and recall in the pixel-based evaluation. (b, d) Precision and recall in the event-based evaluation. The scores at $\geq$~10~\msq{} correspond to the full evaluation (\cref{fig:disturbance_zones}). The precision of the 30~m products remains constant up to 900~\msq{}, as they do not predict smaller disturbances. The input resolution of each product is given in the legend.}
\label{fig:min_size_eval}
\end{figure}

\FloatBarrier
\section{Minimum disturbance size in the training reference}
\label{sec:supp_min_size}

\begin{figure}[htbp]
\centering
\includegraphics[width=0.6\textwidth]{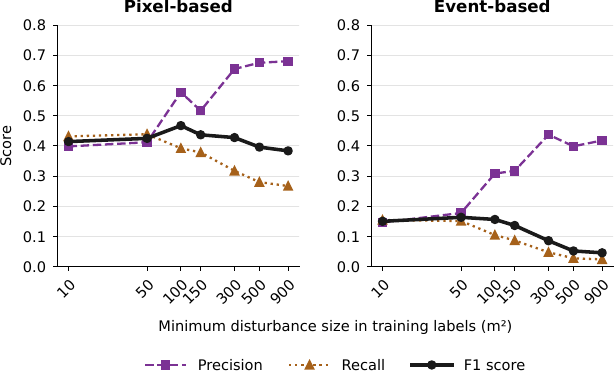}
\caption{\textbf{Effect of the minimum disturbance size in the training reference.} Each point is a SERA-D model trained with a given minimum disturbance size, from 10 to 900~\msq{}. Reference disturbance patches smaller than this size are set to NaN during training, so that they are ignored by the loss (\cref{sec:ablation_setup}). All models are evaluated on the four French test zones against the same reference, which keeps every disturbance down to 10~\msq{}. Precision, recall and F1-score are given in the pixel-based (left) and event-based (right) evaluations. Each point corresponds to a single training run. The final SERA-D model uses a minimum size of 100~\msq{}.}
\label{fig:min_size_training}
\end{figure}

As suggested in \cref{sec:ablation_setup}, a minimum disturbance size that is too small in the training reference may lead the model to produce false detections. We therefore compare the detection performance for different values of this size (\cref{fig:min_size_training}).

The threshold mainly changes the balance between precision and recall. As the minimum size increases, the model detects fewer disturbances, which lowers the recall, but its predictions become more reliable, which raises the precision. The F1-score summarizes this balance differently in the two evaluations. In the pixel-based evaluation, it slightly increases up to 100~\msq{} (from 0.41 to 0.47), then decreases (0.38 at 900~\msq{}). In the event-based evaluation, it remains stable up to 100~\msq{} (0.15 to 0.16), then drops more strongly (0.05 at 900~\msq{}). This difference comes from the weight of small disturbances. They are much more numerous than large ones, but cover little area. In the event-based evaluation, the recall loss on these small disturbances therefore strongly degrades the F1-score. In the pixel-based evaluation, it has little weight, and the precision gain first prevails. The drop in precision at 150~\msq{} probably reflects the variability between training runs, as each threshold was trained only once.

We aimed for a model that produces the most reliable disturbances possible, that is, with the highest precision without losing too much recall. We therefore selected a minimum size of 100~\msq{} for the final SERA-D model. It gives the best pixel-based F1-score, with a much higher precision than the lower thresholds (0.58 against 0.40--0.41), and its event-based F1-score remains close to the best one.

\FloatBarrier
\section{Sensitivity to the training set size}
\label{sec:supp_train_size}

We reproduced the training described in \cref{sec:training} with a reduced amount of training data. The aim was to assess how much the performance depends on the size of the training dataset, and how far this dataset can be reduced. The validation and test sets were kept unchanged. The validation set was used for the learning rate schedule and early stopping, so keeping it identical preserved the training procedure. Keeping the same test set ensured that all models were evaluated in the same way. For each training zone, we randomly selected a given fraction of the training tiles, with a minimum of one tile per zone. The subsets are nested: each fraction includes the tiles of the smaller ones. The oversampling factor of each zone (\cref{sec:augmentation}) was recomputed for each fraction, so that each zone kept approximately the same share of the training samples as with the full dataset. We tested fractions of 1, 5, 15, 25, 50, 75, 90 and 100\% of the training set, corresponding to 27, 127, 379, 630, 1,261, 1,891, 2,270 and 2,521 tiles of 1~\kmsq{}, before oversampling. All other settings were identical, including the pretrained encoder, the loss, the hyperparameters and the maximum of 100 epochs with early stopping. As for the ablation study, these experiments used a minimum disturbance size of 10~\msq{} during training (\cref{sec:ablation_setup}).

\begin{figure}[htbp]
\centering
\includegraphics[width=\textwidth]{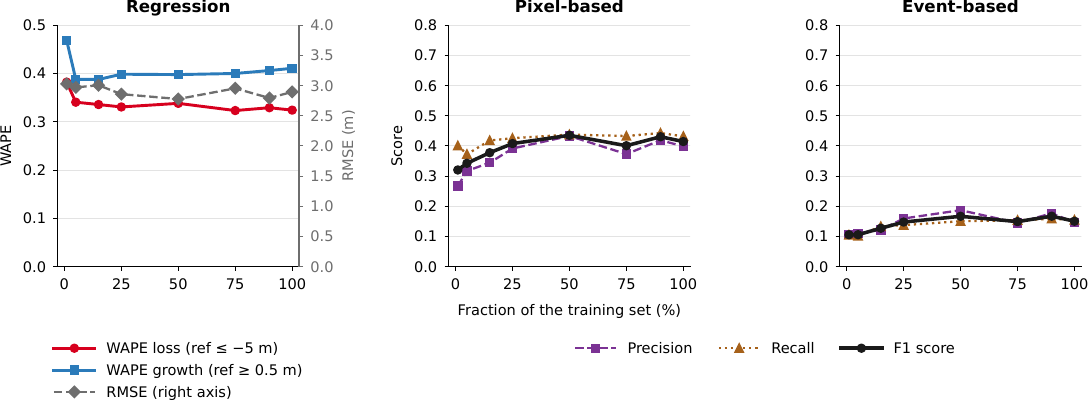}
\caption{\textbf{Effect of the training set size.} Metrics on the four French test zones for models trained on 1\% to 100\% of the training set, with a minimum disturbance size of 10~\msq{}. Left: WAPE on height losses and on growth (left axis) and RMSE (right axis). Center and right: precision, recall and F1-score in the pixel-based and event-based evaluations. Each fraction was trained once.}
\label{fig:train_size}
\end{figure}

The regression metrics stabilize from 5\% of the training set (\cref{fig:train_size}). Between 1\% and 5\%, the WAPE on losses decreases from 38\% to 34\% and the WAPE on growth from 47\% to 39\%, then both remain almost constant. Disturbance detection needs more data, and stabilizes from 25\% of the training set. This improvement mainly comes from the precision: the pixel-based precision increases from 0.27 at 1\% to 0.39 at 25\%, while the recall remains almost stable at about 0.40. From 25\% onwards, the pixel-based F1-score remains between 0.40 and 0.44, and the event-based F1-score between 0.15 and 0.17. The small variations above 25\% probably come from training variance, as each fraction was trained once. The model therefore reaches its final performance with only 25\% of its training dataset, i.e., 630 tiles of 1~\kmsq{}.

\end{document}